%% file: main.tex
\documentclass[10pt,twocolumn,letterpaper]{article}
\PassOptionsToPackage{table}{xcolor}
\usepackage[pagenumbers]{cvpr}

\usepackage[utf8]{inputenc}
\usepackage[T1]{fontenc}
\usepackage{amsfonts}
\usepackage{nicefrac}
\usepackage{microtype}
\usepackage{multirow}
\usepackage{cuted}
\usepackage{array}
\usepackage{threeparttable}
\usepackage{makecell}
\usepackage{pifont}

\usepackage{algorithm}
\usepackage{algpseudocode}
\usepackage{pgfplots}
\pgfplotsset{compat=1.18}

\usepackage{listings}
\lstdefinestyle{prompt}{basicstyle=\scriptsize\ttfamily, columns=fullflexible, keepspaces=true, breaklines=true, breakatwhitespace=false,
  breakindent=0pt, showstringspaces=false, upquote=true, frame=single, rulecolor=\color{gray!45}, backgroundcolor=\color{gray!7},
  framesep=3pt, xleftmargin=4pt, xrightmargin=4pt, aboveskip=5pt, belowskip=5pt}

\definecolor{cvprblue}{rgb}{0.21,0.49,0.74}
\usepackage[hypertexnames=false,breaklinks,colorlinks,allcolors=cvprblue]{hyperref}
\hypersetup{
  pdftitle={DragAV: Motion-Controllable Joint Audio-Video Generation},
  pdfauthor={Guangzhao Li, Jiaming Wang, Huayu Zheng, Qingyan Wei, Xiufeng Song, Yunan Ding, Chaoyang Zhang, Xiaohong Liu}
}
\AtEndPreamble{%
  \crefname{algorithm}{Alg.}{Algs.}%
  \Crefname{algorithm}{Algorithm}{Algorithms}%
}

\makeatletter
\renewcommand\paragraph{\@startsection{paragraph}{4}{\z@}%
  {0.6ex \@plus0.3ex \@minus0.2ex}{-1em}{\normalfont\normalsize\bfseries}}
\makeatother

\input{macros}

\title{DragAV: Motion-Controllable Joint Audio-Video Generation}
\author{%
  Guangzhao Li\textsuperscript{1,2}\quad
  Jiaming Wang\textsuperscript{1,2}\quad
  Huayu Zheng\textsuperscript{1}\quad
  Qingyan Wei\textsuperscript{1}\\[3pt]
  Xiufeng Song\textsuperscript{1}\quad
  Yunan Ding\textsuperscript{3}\quad
  Chaoyang Zhang\textsuperscript{2,4}\quad
  Xiaohong Liu\textsuperscript{1,2,}\thanks{Corresponding author.}\\[6pt]
  {\normalsize \textsuperscript{1}Shanghai Jiao Tong University\qquad
  \textsuperscript{2}Shanghai Innovation Institute}\\
  {\normalsize \textsuperscript{3}Hong Kong Polytechnic University\qquad
  \textsuperscript{4}Xi'an Jiaotong University}\\[4pt]
  {\normalsize \textbf{Project Page:} \href{https://drag-av.github.io/}{\textcolor[HTML]{24567B}{https://drag-av.github.io/}}}%
}

\begin{document}
\maketitle
\input{section/teaser}
\input{section/abs}
\input{section/intro}
\input{section/related_work}
\input{section/method}
\input{section/dataset}
\input{section/benchmark}
\input{section/experiments}
\input{section/conclusion}

{
    \small
    \bibliographystyle{ieeenat_fullname}
    \bibliography{main}
}

\input{supp}

\end{document}

%% file: macros.tex
\newcommand{\method}{\mbox{DragAV}\xspace}
\newcommand{\dataset}{\mbox{DragAV-500K}\xspace}
\newcommand{\bench}{\mbox{DragAV-Bench}\xspace}

\newcommand{\cmark}{\ding{51}}
\newcommand{\xmark}{\ding{55}}
\newcommand{\best}[1]{\textbf{#1}}
\newcommand{\second}[1]{\underline{#1}}

%% file: section/teaser.tex
\begin{strip}
\centering
\includegraphics[width=\linewidth]{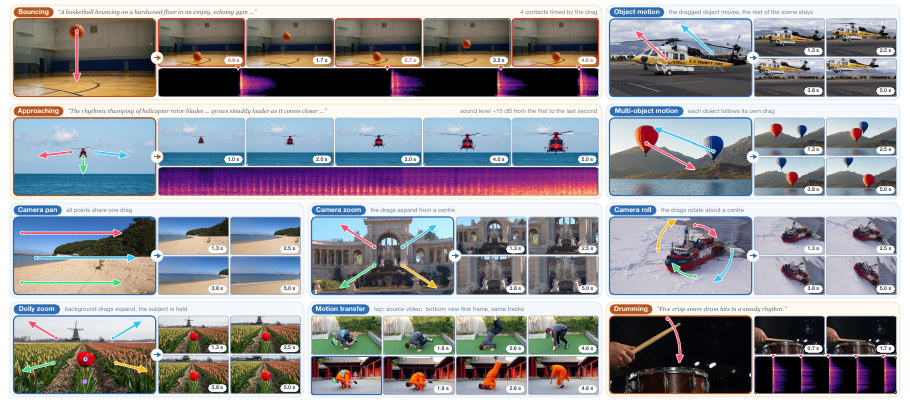}
\captionsetup{hypcap=false}
\captionof{figure}{\textbf{Drag-controlled audio-video generation.}
  Given a first frame, a text prompt, and a set of drags (arrows on the first frame; rings mark points held in place), \method generates a high-quality video that follows the drags, together with its audio track.
  It supports object motion control, camera control, and motion transfer.
  All results include generated audio; three are shown with their mel spectrograms.}
\captionsetup{hypcap=true}
\label{fig:teaser}
\vspace{2mm}
\end{strip}

%% file: section/abs.tex
\begin{abstract}
We present \method, a motion-control framework for joint audio-video generation.
Existing motion conditions are aligned only with the video tokens, so in a joint model the audio is constrained only indirectly and its sound timing is often inconsistent with the specified motion.
\method instead provides each modality with motion signals aligned with its own tokens.
For the video, motion memory tokens compress the trajectory condition into a small set of tokens, and a trajectory-anchored correspondence loss aligns internal attention with the trajectories.
For the audio, kinematics tokens encode the trajectories at the audio frame rate and are visible only to the audio.
Since no public data pairs trajectories with motion-induced audio, we construct \dataset, an open dataset of 500K clips with captions and dense point trajectories, built by screening real videos for motion-produced sounds and generating more clips from real frames.
We also introduce \bench, a benchmark of 1{,}000 clips across 200 categories of sounding objects, which measures whether the video follows the trajectories and, without reference audio, whether the sounds follow the motion.
Extensive experiments show that \method generates video and audio consistent with the specified motion and outperforms existing methods.
\end{abstract}

%% file: section/intro.tex
\section{Introduction}
\label{sec:intro}

Generative models for individual modalities have advanced rapidly.
Text-to-video models~\cite{cogvideox,hunyuanvideo,wan} synthesize high-fidelity and temporally coherent videos, while text-to-audio and text-to-speech models~\cite{audioldm,stableaudioopen,cosyvoice,f5tts} produce realistic sound effects and speech.
Building on these advances, recent work has moved from generating each modality separately, or one conditioned on the other~\cite{mmaudio,hunyuanfoley,thinksound}, toward generating video and audio jointly within a single model~\cite{javisdit,ovi,ltx2,mova,h3}.
Commercial systems such as Veo~3~\cite{veo3} and Sora~2~\cite{sora2} further indicate that text-to-audio-video generation is becoming practical for content creation.

However, these models are controlled mainly through text, which under-specifies both modalities: a prompt can name an action but cannot determine its spatial path, speed, and timing~\cite{motionprompting}, nor the onsets and intensity of the sounds that the motion induces, such as impacts and friction.
Motion control offers a more precise interface: an explicit motion signal, such as point trajectories (\emph{drags})~\cite{dragnuwa,motionctrl,draganything,tora,motionprompting,magicmotion,ati,wanmove}, specifies how objects move in the video and, consequently, when the corresponding sounds occur.
Nevertheless, motion-controllable audio-video generation still faces several challenges~\cite{motionprompting,wanmove,tora3}.
\ding{182}~\textbf{Insufficient Motion Consistency in Video and Audio.}
Motion-controllable video models inject motion signals through auxiliary branches~\cite{tora,motionprompting} or latent feature propagation~\cite{wanmove}, yet the generated motion can still deviate from the control signal.
When transferred to a joint audio-video model, such conditions are aligned with the video tokens but have no counterpart in the audio tokens, so the audio is constrained only indirectly and sound timing is often inconsistent with the specified motion.
\ding{183}~\textbf{Lack of Motion-Sound Training Data.}
No publicly available training data pairs dense trajectories with synchronized audio.
In audio-video datasets such as VGGSound~\cite{vggsound} and AudioSet~\cite{audioset}, much of the audio is speech, dialogue, or music unrelated to visible motion (\eg, about 82\% of AudioSet clips~\cite{mmaudio}), which provides little effective supervision for controlling sound through motion.
To our knowledge, the only audio-video dataset with trajectory annotations, PAV~\cite{tora3}, is not publicly released, and its curation does not explicitly select clips in which the audio is caused by the visible motion.
\ding{184}~\textbf{Lack of Reliable Evaluation.}
There is no large-scale benchmark to accurately and reliably evaluate the consistency among the specified motion, the generated video, and the generated audio.

To address the above challenges, we propose \method, a motion-control framework for joint audio-video generation.
The core idea is to provide each modality with the motion signal in a form aligned with its own tokens: spatio-temporally aligned for the video, and temporally aligned at the audio frame rate for the audio.
For the video, we propose \emph{motion memory tokens}, which compress the trajectory condition encoded by the frozen video VAE into a small set of motion tokens, achieving effective trajectory compression that substantially reduces the conditioning overhead while maintaining high-quality motion control.
Meanwhile, we propose a \emph{trajectory-anchored correspondence loss}, which aligns the attention patterns inside the model with the input trajectories, enabling the generated motion to follow the trajectories more accurately.
For the audio, we encode the kinematics of the trajectories at the audio frame rate into \emph{kinematics tokens} and make them visible only to the audio tokens, giving the audio direct and temporally aligned access to the motion signal.

To address the lack of motion-sound training data, we construct \dataset, a large-scale audio-video motion dataset with captions and dense point trajectories.
Because clips whose sounds are produced by visible motion are rare in real videos, we build \dataset by combining the screening of real videos with generation.
We screen real clips for video quality and for audio produced by the visible action, and use frames of the discarded clips as references to generate additional clips, yielding 500K clips in total.
Since generation starts from frames of real videos, the generated clips inherit the diversity of real-world scenes and remain visually grounded in them.
Compared with existing audio-video datasets, the sounds in \dataset are produced by, and aligned with, the visible motion, providing effective supervision for controlling both modalities through motion.

To establish a rigorous and comprehensive evaluation for motion-controllable audio-video generation, we introduce \bench, a benchmark that measures the consistency among the specified motion, the generated video, and the generated audio.
Compared with existing benchmarks~\cite{wanmove,magicmotion,javisdit}, which cover either motion control on silent video or text-guided audio-video generation alone, \bench provides diverse sound-producing motion scenarios and reliable annotations of both point trajectories and sound onsets.
Concretely, \bench contains 1{,}000 clips across 200 categories of sounding objects, each provided with a first frame, a caption, and point trajectories.
For each generated sample, it measures whether the video follows the input trajectories and whether the sound events follow the specified motion, the latter without relying on reference audio.
Extensive experiments on \bench show that \method generates high-quality video and audio consistent with the specified motion across a variety of motion-control tasks, significantly outperforming state-of-the-art methods.

Our contributions are as follows:
\begin{itemize}
  \item We propose \method, a motion-control framework for joint audio-video generation. It provides each modality with motion signals aligned with its own tokens: motion memory tokens and a correspondence loss for the video, and audio-only kinematics tokens for the audio.
  \item We construct \dataset, a large-scale audio-video motion dataset of 500K clips with captions and dense point trajectories. Its sounds are produced by, and highly aligned with, the visible motion, which effectively supervises motion-controllable audio-video generation. To our knowledge, it is the first fully open-source dataset of this kind.
  \item We introduce \bench, a benchmark for motion-controllable audio-video generation. It contains 1{,}000 clips across 200 categories of sounding objects and measures the consistency of both the generated video and the generated audio with the specified motion.
  \item Experiments on \bench show that \method supports various motion-control tasks and generates high-quality video and audio consistent with the specified motion, significantly outperforming state-of-the-art methods.
\end{itemize}

%% file: section/related_work.tex
\section{Related Work}
\label{sec:related}

\paragraph{Joint audio-video generation.}
Beyond image synthesis~\cite{xin2025luminadimoo,luo2026sketchthenpaint} and reference-guided editing~\cite{zheng2026a2edit,li2026insertfuse,zhao2026openloop}, video models can preserve motion during editing~\cite{li2026flowdirector} or generate editable layers~\cite{li2026layert2v}.
Video-to-audio models add audio to video~\cite{mmaudio,hunyuanfoley,thinksound,foleycrafter}, some with timing cues~\cite{syncfusion,videofoley,sketch2sound}, while joint models~\cite{javisdit,ovi,ltx2,mova,universe1,h3,veo3,sora2} generate both from text and optionally a first frame, leaving motion and sound timing to the model.
\method instead generates both under explicit motion control.

\paragraph{Motion-controllable generation.}
Motion can be estimated from observed frames~\cite{wu2023accflow,wu2026pairformer}, inferred for frame interpolation~\cite{li2022hvfi,wu2024pervfi}, or predicted to guide robot learning~\cite{wu2026mwam}.
Trajectory-controlled video models inject trajectories via motion encoders~\cite{dragnuwa,motionctrl,draganything,tora,motionprompting,magicmotion,motionpro}, first-frame latents along them~\cite{ati,wanmove}, or track embeddings~\cite{motionstream}, but generate only silent video.
AVControl~\cite{avcontrol} and Tora3~\cite{tora3} bring trajectories to joint audio-video models, yet their video and audio remain insufficiently consistent with the specified motion.
\method instead gives each modality a motion signal aligned with its own tokens.
Our motion representation relates to visual token merging~\cite{luo2025trpts} and our correspondence loss to intermediate supervision in diffusion models~\cite{wei2026stepopd}.
Compressing the input sequence is complementary to reducing attention memory through KV cache quantization, as studied in diffusion language models~\cite{tai2026kvcache}.

\paragraph{Datasets and benchmarks.}
AudioSet~\cite{audioset} and VGGSound~\cite{vggsound} mostly contain speech, conversation, and background music~\cite{mmaudio}, weakly related to visible motion.
The Greatest Hits~\cite{greatesthits} has only 977 contact-sound videos, too few for large-scale training, and PAV~\cite{tora3} provides object trajectories but selects clips by visual motion alone and is not public.
Visual restoration~\cite{li2023fastllve,wu2019pred}, action recognition~\cite{liu2026scenevlp}, and image--caption matching~\cite{wu2023cheapfake} alone cannot establish whether a visible action produced the recorded sound.
MICE-Bench~\cite{luo2026micebench} evaluates fidelity to multiple image references.
MoveBench~\cite{wanmove} and MagicBench~\cite{magicmotion} evaluate trajectory accuracy on silent video, while JavisBench~\cite{javisdit}, Verse-Bench~\cite{universe1}, and AcoustiTrace~\cite{acoustitrace} evaluate audio-video synchronization~\cite{synchformer,mmaudio,avalign} without motion input.
\dataset instead pairs dense point trajectories with motion-induced sounds, and \bench tests on 1{,}000 clips whether both modalities follow the specified motion.

%% file: section/method.tex
\section{Method}
\label{sec:method}

\begin{figure*}[t]
  \centering
  \includegraphics[width=0.95\linewidth]{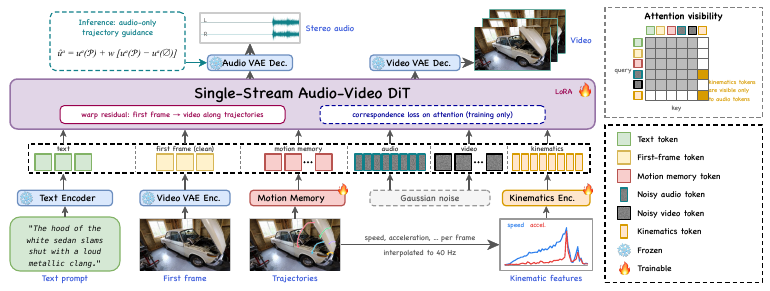}
  \caption{\textbf{Overview of \method.}
  Given a text prompt, a first frame, and point trajectories, we encode the trajectories into motion memory tokens and kinematics tokens, where the latter are visible only to the audio tokens.
  A single-stream audio-video DiT denoises the audio and video tokens jointly, and the VAE decoders output the stereo audio and the video.}
  \label{fig:method}
\end{figure*}

Given a first frame $\mathbf{I}$, a text prompt $\tau$, and $K$ point trajectories $\mathcal{P}=\{(\mathbf{p}_k^f, o_k^f)\}$, we generate an $F$-frame video $x^v$ that follows $\mathcal{P}$ and a stereo audio track $x^a$ whose motion-induced sounds align with $\mathcal{P}$ in time.
Here, $\mathbf{p}_k^f\in\mathbb{R}^2$ is the position of point $k$ in frame $f$, and $o_k^f\in\{0,1\}$ is its visibility.

Our base model~\cite{h3} is a single-stream audio-video generator with three encoders and one transformer (\cref{fig:method}).
A text encoder $\mathcal{E}_{\text{txt}}$ maps the prompt to text tokens.
A video VAE $\mathcal{E}_v$ compresses the video by $16\times$ in space and about $4\times$ in time.
The same VAE encodes the first frame $\mathbf{I}$ into first-frame tokens, which stay noise-free and serve as the image condition.
An audio VAE $\mathcal{E}_a$ encodes the stereo waveform into latents at 40\,Hz.
The transformer splits the video latents into $2{\times}2$ patches, concatenates text, first-frame, audio, and video tokens into one sequence, and applies full self-attention.
Audio and video tokens share the time axis of the rotary position embedding (RoPE).
We denote the sets of first-frame, target video, and audio tokens by $\mathcal{I}$, $\mathcal{V}$, and $\mathcal{A}$, and the hidden states at layer $l$ by $\mathbf{h}^l$.

Our key idea is to inject the trajectories into each modality on its native token grid: the video is conditioned on motion memory tokens (\cref{sec:method:memory}) and supervised by a correspondence loss (\cref{sec:method:corr}), and the audio is conditioned on kinematics tokens at the audio frame rate (\cref{sec:method:audio}).
\Cref{sec:method:training} describes training and inference.

\subsection{Motion Memory Tokens}
\label{sec:method:memory}

\paragraph{Dense condition.}
We assign each point a unique random color that identifies it across frames.
We rasterize each visible point as a fixed-radius disk on a black canvas and obtain a trajectory video $R(\mathcal{P})$ at the output resolution.
The frozen video VAE $\mathcal{E}_v$ encodes $R(\mathcal{P})$, and a linear layer $W_c$ projects the latents to the hidden size:
\begin{equation}
  \mathbf{c} = W_c\,\mathcal{E}_v\big(R(\mathcal{P})\big) + \mathbf{e}_c,
  \label{eq:condition}
\end{equation}
where $\mathbf{e}_c$ is a learnable type embedding.
Hence, $\mathbf{c}$ lies on the spatio-temporal grid of the video tokens, and $\mathbf{c}_i$ encodes the points within video token $i$.
AVControl~\cite{avcontrol} also encodes rendered tracks with the video VAE; we further give each condition token the RoPE position of the video token it covers and, like the first-frame tokens, the clean timestep.

\paragraph{Motivation.}
The dense condition adds one token per video token and nearly doubles the sequence length.
However, points on the same object exhibit coherent motion, so the condition admits a compact per-group representation instead of a per-location one.
We therefore replace $\mathbf{c}$ in the sequence with motion memory tokens.

\paragraph{Motion groups.}
For each point $k$, we average its visible positions over the video frames covered by each latent frame and obtain a path $\bar{\mathbf{p}}_k^1,\dots,\bar{\mathbf{p}}_k^T$.
We describe each point by its displacement path and its start position:
\begin{equation}
  \mathbf{z}_k = \Big[\tfrac{\alpha}{\sqrt{T}D}\big(\bar{\mathbf{p}}_k^{t}-\bar{\mathbf{p}}_k^{1}\big)_{t=1}^{T},\ \tfrac{1}{D}\bar{\mathbf{p}}_k^{1}\Big],
  \label{eq:group}
\end{equation}
where $T$ is the number of latent frames, $D$ is the frame diagonal, and $\alpha$ weights displacement against start position.
Running $k$-means on $\mathbf{z}_k$ yields $G$ motion groups, whose points move similarly and start close to each other.

\paragraph{Memory tokens.}
We construct one memory token per motion group and latent frame.
Let $\mathcal{K}_{g,t}$ be the points of group $g$ visible at latent frame $t$, and $i(k,t)$ the video token that point $k$ occupies at frame $t$.
Each memory token averages the condition tokens at these locations and adds a group embedding:
\begin{equation}
  \mathbf{m}_{g,t} = \frac{1}{|\mathcal{K}_{g,t}|}\sum_{k\in\mathcal{K}_{g,t}} \mathbf{c}_{i(k,t)} + \mathbf{e}_g,
  \label{eq:memory}
\end{equation}
where the learnable group embedding $\mathbf{e}_g$ identifies the group across frames.
The token takes the RoPE position of the centroid of group $g$ at frame $t$.
Hence, $\mathbf{m}_{g,1},\dots,\mathbf{m}_{g,T}$ form a coarse trajectory of group $g$.

\paragraph{Pooled tokens.}
Group averaging discards the spatial extent of each group.
We therefore also average-pool $\mathbf{c}$ over $s{\times}s$ cells in each latent frame and place each pooled token at the mean position of its cell.
In our setting, this reduces the condition tokens per latent frame from 264 to at most 82.

\paragraph{Warp residual.}
The condition tokens encode the motion of the points but not their appearance.
Following prior work that transfers first-frame appearance along the motion~\cite{tora3,wanmove,ati,mofavideo,motioni2v}, we bilinearly warp the first-frame hidden states along the trajectories to the target video tokens before selected layers, obtaining $\tilde{\mathbf{h}}_i$.
We add it as a gated residual, $\mathbf{h}_i \leftarrow \mathbf{h}_i + \boldsymbol{\gamma}\,\rho_i(\tilde{\mathbf{h}}_i-\mathbf{h}_i)$, where $\rho_i\in[0,1]$ is the trajectory coverage of token $i$ and $\boldsymbol{\gamma}$ is a zero-initialized gate.

\subsection{Trajectory-Anchored Correspondence Loss}
\label{sec:method:corr}

Video DiTs establish cross-frame correspondence in their attention~\cite{difftrack}, which implicitly encodes motion trajectories.
The input trajectories provide its ground truth.
If a point moves from $\mathbf{p}^1$ in the first frame to $\bar{\mathbf{p}}^t$ in latent frame $t$, the video token at $\bar{\mathbf{p}}^t$ should attend to the first-frame token at $\mathbf{p}^1$, where its content originates.
We therefore supervise this attention with a trajectory-anchored correspondence loss.

\paragraph{Correspondence pairs.}
For each point $k$ visible at latent frame $t$, the video token $i(k,t)$ (\cref{sec:method:memory}) serves as a query.
Its target $\mathbf{y}_i$ distributes the start position $\mathbf{p}_k^1$ bilinearly over the four nearest first-frame tokens.
We keep only points that have left their start token, since stationary points yield trivial correspondences.
When several points fall in the same token, we average their targets.
These tokens form the query set $\mathcal{Q}$.

\paragraph{Attention readout.}
At each selected layer $l\in\mathcal{L}$, we compute the attention of query $i$ with the layer's own queries and keys, normalize it over the first-frame tokens only, and average it over the $H$ heads:
\begin{equation}
  A^l_{ij} = \frac{1}{H}\sum_{h=1}^{H}\operatorname*{softmax}_{j\in\mathcal{I}}\Big(\frac{\mathbf{q}^{l,h}_i\cdot\mathbf{k}^{l,h}_j}{\sqrt{d}}\Big),
  \label{eq:corr_attn}
\end{equation}
where $\mathbf{q}^{l,h}_i$ and $\mathbf{k}^{l,h}_j$ are the query and key vectors of head $h$, and $d$ is their dimension.
Thus, $A^l_i$ is a distribution over the first-frame tokens, whose mode indicates the first-frame location matched by token $i$.

\paragraph{Loss.}
We minimize the readout cross-entropy:
\begin{equation}
  \mathcal{L}_{\text{corr}} = -\sum_{l\in\mathcal{L}}\frac{1}{|\mathcal{Q}|}\sum_{i\in\mathcal{Q}}\sum_{j\in\mathcal{I}} y_{ij}\log A^l_{ij}.
  \label{eq:corr}
\end{equation}
$\mathcal{L}_{\text{corr}}$ applies only during training and adds no parameters or inference cost.
Unlike Track4Gen~\cite{track4gen}, which supervises features through a refiner, we supervise attention directly.

\begin{figure*}[t]
  \centering
  \includegraphics[width=0.95\linewidth]{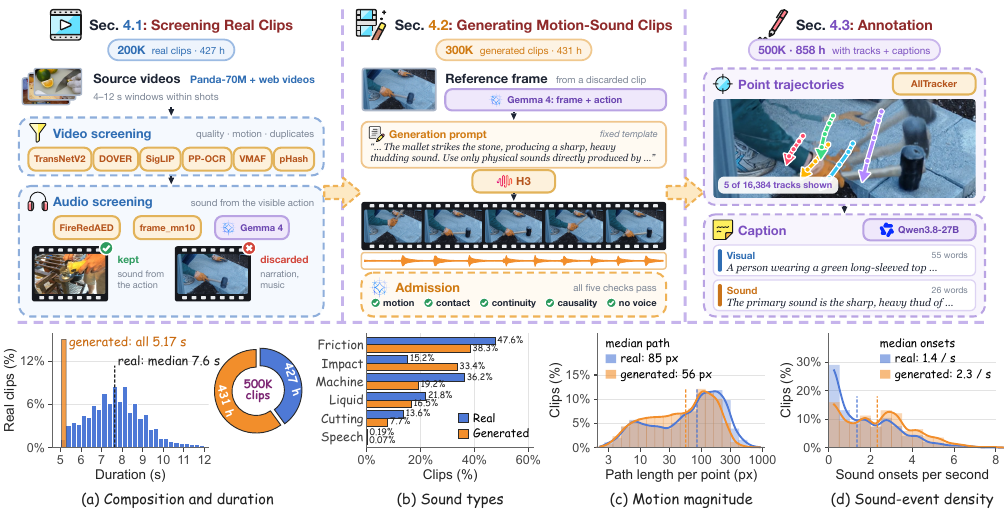}
  \caption{\textbf{Overview of \dataset.}
  \emph{Top:} construction pipeline.
  \emph{Bottom:} statistics of the real and generated subsets: (a)~duration and composition, (b)~share of captions mentioning each sound type, (c)~motion magnitude, measured as the per-clip median path length of the tracked points, and (d)~sound onsets per second.}
  \label{fig:dataset_pipeline}
  \label{fig:dataset_stats}
\end{figure*}

\subsection{Audio-Only Kinematics Tokens}
\label{sec:method:audio}

\paragraph{Kinematic features.}
Motion-induced sounds depend on object speed and abrupt motion changes; \eg, impacts coincide with sharp decelerations.
For each point $k$, we compute its speed and acceleration from the displacements between consecutive frames, using only frames in which it is visible:
\begin{equation}
  s_k^f = r\,\|\mathbf{d}_k^f\|,\qquad
  a_k^f = r\,\|\mathbf{d}_k^f-\mathbf{d}_k^{f-1}\|,
  \label{eq:kin_point}
\end{equation}
where $\mathbf{d}_k^f = \mathbf{p}_k^f-\mathbf{p}_k^{f-1}$, positions are normalized by the frame width, and $r$ is the video frame rate.
We summarize these quantities over the points into a per-frame feature $\boldsymbol{\phi}^f$, including statistics of speed, acceleration, and deceleration, the fraction of direction reversals, the speed-weighted centroid, and visibility changes.
We linearly interpolate $\boldsymbol{\phi}^f$ to the 40\,Hz audio frames to obtain $\boldsymbol{\phi}_n$ at audio frame $n$.

\paragraph{Kinematics tokens.}
An encoder with two temporal convolutions and a linear layer maps $\boldsymbol{\phi}_n$ to a kinematics token $\boldsymbol{\kappa}_n$ and adds a learnable type embedding.
Each $\boldsymbol{\kappa}_n$ shares the RoPE time index of the audio tokens at frame $n$.
We append these tokens $\mathcal{M}$ to the sequence and mask their attention: only audio tokens attend to $\mathcal{M}$, which attends only to itself.

Tora3~\cite{tora3} feeds object-level kinematic features at the video latent rate to its audio branch through added cross-attention layers, and aligns time by rescaling RoPE indices.
Instead, we place the kinematics tokens on the audio clock in the same sequence and reuse the base model's attention.

\begin{table}[t]
  \centering
  \small
  \vspace{-2mm}
  \caption{\textbf{Comparison with existing datasets.}
  ``Trajectories'' gives the type of motion annotation, and ``Motion-sound screening'' indicates that clips are selected for audio produced by visible motion.
  ``--'' denotes a value not reported in the original paper.}
  \label{tab:dataset_comparison}
  \setlength{\tabcolsep}{3pt}
  \resizebox{\linewidth}{!}{%
  \begin{tabular}{lrrcccc}
    \toprule
    Dataset & Clips & Hours & Audio & Trajectories & \begin{tabular}[c]{@{}c@{}}Motion-sound\\screening\end{tabular} & Public \\
    \midrule
    VGGSound~\cite{vggsound}          & 200K & 550 & \cmark & \xmark & \xmark & \cmark \\
    AudioSet~\cite{audioset}          & 2.1M & 5.8K & \cmark & \xmark & \xmark & \cmark \\
    Greatest Hits~\cite{greatesthits} & 977 & $\sim$9.5 & \cmark & \xmark & \cmark & \cmark \\
    MagicData~\cite{magicmotion}      & 23K & -- & \xmark & Mask / box & \xmark & \cmark \\
    PAV~\cite{tora3}                  & 460K & -- & \cmark & Point & \xmark & \xmark \\
    \midrule
    \dataset                          & 500K & 858 & \cmark & Dense point & \cmark & \cmark \\
    \bottomrule
  \end{tabular}}
\vspace{-2mm}
\end{table}

\subsection{Training and Inference}
\label{sec:method:training}

\paragraph{Objective.}
We follow the flow-matching objective of the base model.
For clean latents $x_0$, noise $\epsilon$, and a noise level $\sigma\in[0,1]$, the noisy latent is $x_\sigma = (1-\sigma)\,x_0 + \sigma\,\epsilon$, and the model predicts the velocity $u = x_0-\epsilon$ for both video and audio:
\begin{equation}
  \mathcal{L}_{\text{fm}} = \big\|u^v_\theta - u^v\big\|^2 + \lambda_a\big\|u^a_\theta - u^a\big\|^2,
  \label{eq:fm}
\end{equation}
where $\lambda_a$ weights the audio loss.
The total objective adds the correspondence loss:
\begin{equation}
  \mathcal{L} = \mathcal{L}_{\text{fm}} + \lambda_{\text{corr}}\,\mathcal{L}_{\text{corr}}.
  \label{eq:total}
\end{equation}

\paragraph{Training.}
We fine-tune the base model with LoRA~\cite{lora} and train the new modules jointly.
For each clip, we sample a random subset of trajectories with visible start points from the dense annotations (\cref{sec:dataset:annotation}).
With a small probability, we drop all trajectory inputs, so that the model also learns the trajectory-free prediction used in \cref{eq:guidance}.

\paragraph{Inference.}
At inference, we encode the user-specified trajectories as in training (\cref{sec:method:memory,sec:method:audio}).
Starting from Gaussian noise, we integrate the predicted velocities with the sampler of the base model and decode the latents with the VAE decoders.
To strengthen the effect of the trajectories on the audio, we apply classifier-free guidance to the audio velocity only.
Each denoising step adds one forward pass without the trajectory inputs:
\begin{equation}
  \hat{u}^a = u^a_\theta(x_\sigma \mid \mathcal{P}) + w\big(u^a_\theta(x_\sigma \mid \mathcal{P}) - u^a_\theta(x_\sigma \mid \varnothing)\big),
  \label{eq:guidance}
\end{equation}
where $\varnothing$ denotes the removed trajectories, and we omit $\mathbf{I}$ and $\tau$ for brevity.
For the video, we use the conditional velocity.

%% file: section/dataset.tex
\section{\dataset}
\label{sec:dataset}

\begin{figure}[t]
  \centering
  \includegraphics[width=\linewidth]{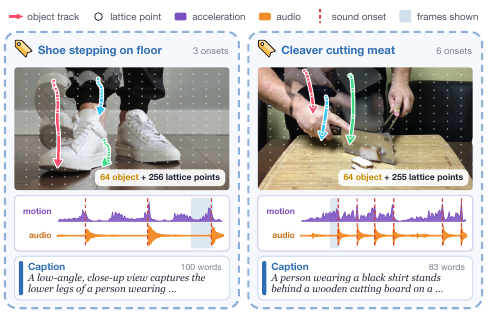}
  \caption{\textbf{Samples of \bench.}
  Each image overlays frames of one motion; arrows mark object trajectories. Plots below show motion acceleration and audio; dashed lines mark sound onsets.}
  \label{fig:bench_overview}
\end{figure}

\dataset is an audio-video motion dataset in which every clip has synchronized audio, a caption, and dense point trajectories.
We build it in three steps (\cref{fig:dataset_pipeline}).
We first screen real clips and keep those whose audio is produced by a visible physical action (\cref{sec:dataset:filter}).
We then generate new clips from frames of the discarded clips and screen them again (\cref{sec:dataset:generation}).
Finally, we annotate all admitted clips with point trajectories and captions (\cref{sec:dataset:annotation}).
\Cref{sec:dataset:stats} reports the statistics and compares \dataset with existing datasets.

\subsection{Screening Real Clips}
\label{sec:dataset:filter}

\begin{table*}[t]
  \centering
  \small
  \vspace{-4mm}
  \caption{\textbf{Quantitative comparison on \bench.}
  Best results are in \textbf{bold} and second-best \underline{underlined}.
  EPE is in pixels and ETE in milliseconds.
  --: the method generates no audio.}
  \label{tab:main}
  \setlength{\tabcolsep}{4.5pt}
  \begin{tabular}{ll c cc ccc ccc}
    \toprule
    & & Video-motion & \multicolumn{2}{c}{Audio-motion} & \multicolumn{3}{c}{Video quality} & \multicolumn{3}{c}{Audio quality} \\
    \cmidrule(lr){3-3}\cmidrule(lr){4-5}\cmidrule(lr){6-8}\cmidrule(lr){9-11}
    Type & Method & EPE$\downarrow$ & AMC$\uparrow$ & ETE$\downarrow$ & FVD$\downarrow$ & PSNR$\uparrow$ & SSIM$\uparrow$ & FAD$\downarrow$ & CU$\uparrow$ & PQ$\uparrow$ \\
    \midrule
    \multirow{3}{*}{TI2AV} & MOVA~\cite{mova} & 103.51 & 0.066 & 258 & 210.7 & 14.11 & 0.499 & 0.216 & 5.77 & 6.54 \\
    & LTX-2~\cite{ltx2} & 91.16 & 0.054 & 292 & 244.1 & 14.71 & 0.514 & 0.693 & \second{6.20} & \second{6.79} \\
    & H3~\cite{h3} & 81.45 & 0.080 & 248 & \second{106.3} & 14.87 & 0.521 & \best{0.129} & 5.90 & 6.76 \\
    \midrule
    \multirow{2}{*}{\makecell[l]{Motion-ctrl.\\video}} & Wan-Move~\cite{wanmove} & \second{17.21} & -- & -- & 112.8 & \second{18.77} & \second{0.688} & -- & -- & -- \\
    & ATI~\cite{ati} & 33.33 & -- & -- & 191.6 & 15.04 & 0.499 & -- & -- & -- \\
    \midrule
    & AVControl~\cite{avcontrol} & 39.70 & \second{0.167} & \second{204} & 116.7 & 16.53 & 0.591 & 0.301 & 5.93 & 6.49 \\
    \multirow{-2}{*}{\makecell[l]{Motion-ctrl.\\audio-video}} & \cellcolor{gray!15}\method (Ours) & \cellcolor{gray!15}\best{7.65} & \cellcolor{gray!15}\best{0.406} & \cellcolor{gray!15}\best{101} & \cellcolor{gray!15}\best{66.2} & \cellcolor{gray!15}\best{20.76} & \cellcolor{gray!15}\best{0.691} & \cellcolor{gray!15}\second{0.215} & \cellcolor{gray!15}\best{6.51} & \cellcolor{gray!15}\best{7.03} \\
    \bottomrule
  \end{tabular}
\end{table*}

\begin{figure*}[t]
  \centering
  \includegraphics[width=0.95\linewidth]{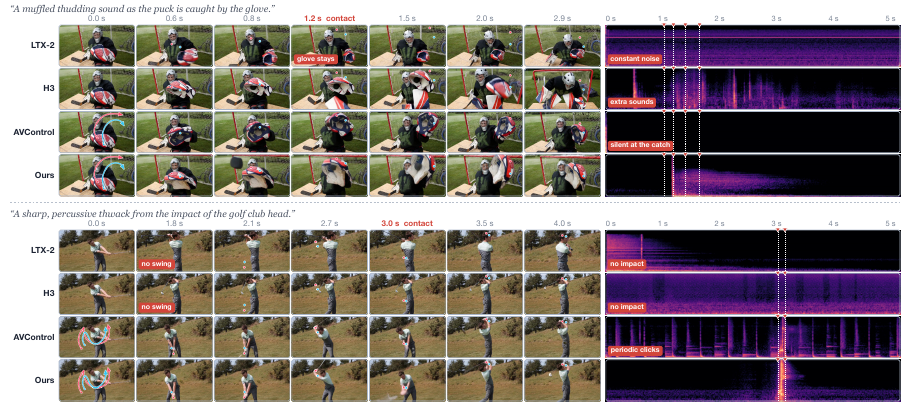}
  \caption{\textbf{Qualitative comparison} on two clips of \bench.
  All methods receive the same first frame and text, and AVControl and \method also receive the drags.
  The first column overlays the drags on the first frame of the methods that receive them, dots mark where the drags place their points in the later frames, red times and dashed lines mark the contacts, and red tags mark failures.}
  \label{fig:qualitative}
\end{figure*}

We collect audio-video clips from open datasets~\cite{panda70m} and web videos, and screen their video and audio separately.

\paragraph{Video screening.}
We split each source video into shots with TransNetV2~\cite{transnetv2} and cut 4--12\,s windows within each shot.
We discard windows with low resolution, low technical quality (\eg, blur or poor exposure) measured by DOVER~\cite{dover}, or low scores from a SigLIP-based aesthetic predictor~\cite{siglip}.
We also discard windows with text overlays detected by OCR~\cite{paddleocr3} and near-static windows whose VMAF motion score~\cite{vmaf} is below 0.2.
Finally, we remove near-duplicates with perceptual hashing.

\paragraph{Audio screening.}
We first use the audio event detectors FireRedAED~\cite{fireredasr2s} and frame\_mn10~\cite{pretrainedsed} to discard clips containing vocalizations.
We then use Gemma~4~\cite{gemma4} to discard clips whose audio is not produced by the visible action, \eg, narration, music, or off-screen sounds.

\subsection{Generating Motion-Sound Clips}
\label{sec:dataset:generation}

Since clips whose audio is produced by the visible motion are rare in web videos, screening alone cannot yield a dataset of sufficient scale.
We therefore complement screening with generation.
A discarded clip may still show a usable physical scene even when its audio is unsuitable, and we use its frames as references to generate new clips whose audio is produced by the depicted action.

For each discarded clip, we use Gemma~4 to select a frame that shows a clear physical scene and to describe a sound-producing action in it.
We convert the description into a generation prompt with a fixed template, and use H3~\cite{h3} to generate an audio-video clip from the frame and the prompt.
We use Gemma~4 to screen each generated clip on five criteria: motion plausibility, contact and deformation, object continuity, audio-visual causality, and absence of vocalizations.
We keep only clips that pass all five.

\subsection{Annotation}
\label{sec:dataset:annotation}

We track a $128{\times}128$ grid of points from the first frame with AllTracker~\cite{alltracker}, yielding 16{,}384 trajectories per clip with per-frame visibility.
We use Qwen3.8-27B~\cite{qwen38} to caption each clip from its video, with the scene and sound notes from Gemma~4 as auxiliary input.
Each caption covers the visuals and the soundscape, with a median of about 90 words.

\subsection{Statistics and Comparison}
\label{sec:dataset:stats}

\paragraph{Statistics.}
\dataset contains 500K clips (858 hours): 200K real clips (427 hours) and 300K generated clips (431 hours).
The bottom row of \cref{fig:dataset_stats} compares the two subsets.
Real clips last 5.2--12\,s with a median of 7.6\,s, and 98.5\% of them are $1920{\times}1080$.
All generated clips last 5.17\,s at $1344{\times}768$ (\cref{fig:dataset_stats}a).

\paragraph{Motion and sound events.}
Keyword matching on the captions shows that physical interactions such as friction and impact dominate the sounds (\cref{fig:dataset_stats}b).
Fewer than 0.2\% of the captions in either subset mention speech.
For the remaining statistics, we randomly sample 1{,}500 clips from each subset.
Both subsets cover a wide range of motion magnitudes (\cref{fig:dataset_stats}c), with a median of 85\,px for real clips and 56\,px for generated clips on a $704{\times}384$ canvas.
Generated clips contain denser sound events, with a median of 2.3 onsets per second against 1.4 for real clips (\cref{fig:dataset_stats}d).

\paragraph{Comparison with existing datasets.}
\Cref{tab:dataset_comparison} compares \dataset with existing datasets.
Audio-video datasets such as VGGSound and AudioSet provide no trajectories, and video datasets with motion annotations provide no audio.
PAV provides both but is not released, and it selects clips by motion type rather than by whether the audio is produced by the visible motion.
\dataset provides both for every clip, screens its real and generated subsets for motion-produced sound, and is publicly released.

%% file: section/benchmark.tex
\section{\bench}
\label{sec:bench}

Existing benchmarks evaluate either motion control on silent video~\cite{wanmove,magicmotion} or text-guided audio-video generation~\cite{javisdit}, and thus provide no sound-producing motion scenarios, no sound onsets tied to trajectories, and no metric for whether the audio follows the motion.
We introduce \bench, which contains 1{,}000 clips from \dataset, excluded from training, across 200 categories of sounding objects.
Each clip is 5.17\,s long at 24\,fps and provides a first frame, a caption, and point trajectories (\cref{fig:bench_overview}).

\bench offers three key features.
\textbf{(i) Diverse sound-producing motion scenarios.}
In every clip, a single moving object produces discrete sound events, with no speech, music, or background noise.
No category contributes more than 30 clips.
\textbf{(ii) Reliable annotations.}
The input trajectories comprise 64 points on the moving object and up to 256 lattice points that anchor the rest of the frame, taken from the dense tracks of \dataset; another 1{,}500 points are withheld for scoring.
We detect sound onsets in the reference audio and verify that they coincide with abrupt motion changes.
\textbf{(iii) Motion-consistency metrics.}
For video-motion alignment, we use the end-point error (EPE) between the withheld reference trajectories and those tracked in the generated video.
For audio-motion alignment, we propose the audio-motion contact score (AMC), which correlates the spectral flux of the generated audio with the acceleration of the reference trajectories.
AMC is high only when sound events occur at abrupt motion changes, and it requires no reference audio.

%% file: section/experiments.tex
\section{Experiments}
\label{sec:experiments}

\subsection{Experimental Setup}
\label{sec:exp:setup}

\paragraph{Implementation details.}
We use MiniMax-H3~\cite{h3} as the base model, fine-tune all attention and feed-forward layers with LoRA~\cite{lora} of rank 128, and train the new modules from scratch.
We train for one epoch on \dataset with AdamW, batch size 16, and learning rates of $3{\times}10^{-5}$ (LoRA) and $10^{-4}$ (new modules).
We set $\lambda_a=1$, $\lambda_{\text{corr}}=0.05$, $\alpha=2$, $G=16$, and $s=2$.
We apply $\mathcal{L}_{\text{corr}}$ at layers 35, 36, and 48: before training, they have the highest correspondence accuracy among layers with above-median first-frame attention.
At inference, we sample 30 steps with $w=5$.

\paragraph{Metrics.}
We evaluate on all 1{,}000 clips of \bench.
EPE, computed on the withheld points with AllTracker~\cite{alltracker}, measures video-motion consistency.
AMC and the event timing error (ETE) of Tora3~\cite{tora3} measure audio-motion consistency.
For video quality, we report FVD~\cite{fvd}, PSNR, and SSIM~\cite{ssim}.
For audio quality, we report FAD~\cite{fad} on CLAP~\cite{clap} embeddings and the content usefulness (CU) and production quality (PQ) of Audiobox Aesthetics~\cite{audiobox_aesthetics}.

\paragraph{Baselines.}
We compare with three groups of methods.
Text-and-image-to-audio-video (TI2AV) models, MOVA~\cite{mova}, LTX-2~\cite{ltx2}, and H3~\cite{h3}, take only the first frame and the text.
Motion-controllable video models, Wan-Move~\cite{wanmove} and ATI~\cite{ati}, generate no audio, so we report only their video metrics.
AVControl~\cite{avcontrol} generates both modalities, but its trajectories control only the video.
We exclude Tora3~\cite{tora3}, whose code and models are not public.
We run each baseline with its official recommended settings and resize all outputs to a common resolution.
We use the 360p model of MOVA and the trajectory IC-LoRA that AVControl releases on LTX-2.3, and we feed ATI the 20 top-ranked object points per clip, within its training range of 1--20 points.

\subsection{Comparison with Existing Methods}
\label{sec:exp:main}

\paragraph{Results.}
TI2AV models ignore the drags: their EPE (81.45--103.51\,px) exceeds that of a static video (74.38\,px), so the first frame and the text do not determine the motion.
Wan-Move and ATI follow the drags (EPE of 17.21 and 33.33\,px), and \method further lowers EPE to 7.65\,px while also generating audio.
AVControl controls only the video: its AMC (0.167) exceeds that of the TI2AV models (0.054--0.080), but its ETE (204\,ms) is close to that of audio taken from another clip (208\,ms).
Thus, conditioning only the video on motion does not make the audio follow the motion.
\method more than doubles the AMC of every baseline (0.406) and reduces ETE to 101\,ms, close to the 97\,ms of the real audio.
\method achieves the best FVD, PSNR, SSIM, CU, and PQ (\cref{tab:main}): PSNR and SSIM rise because the generated motion matches the reference, and its FAD (0.215) is second only to that of H3 (0.129).
\Cref{fig:qualitative} shows the same trend: only \method produces sound exactly at the drag contacts.

\paragraph{User study.}
We also run a two-alternative forced-choice (2AFC) user study.
Participants compare \method with each baseline on drag following, audio-motion consistency, and overall quality.
24 participants judge 50 samples per baseline, and \method wins 78.4\% of the comparisons.

\begin{table}[t]
  \centering
  \small
  \vspace{-2mm}
  \caption{\textbf{Ablation studies on \bench.}
  All variants use the same training steps.
  Tokens: maximum condition tokens per latent frame.
  Time: seconds per training step on 16 GPUs.
  Best results are in \textbf{bold} and second-best \underline{underlined}.}
  \label{tab:ablation}
  \setlength{\tabcolsep}{3pt}
  \resizebox{\linewidth}{!}{%
  \begin{tabular}{l cc ccccc}
    \toprule
    Variant & Tokens & Time & EPE$\downarrow$ & AMC$\uparrow$ & ETE$\downarrow$ & FVD$\downarrow$ & FAD$\downarrow$ \\
    \midrule
    \multicolumn{8}{l}{\textit{Motion memory tokens}} \\
    Dense condition & 264 & 22.8 & 8.83 & 0.403 & \second{102} & 74.6 & \second{0.216} \\
    \midrule
    \multicolumn{8}{l}{\textit{Correspondence loss}} \\
    w/o $\mathcal{L}_{\text{corr}}$ & 82 & 15.9 & 9.71 & \second{0.404} & \second{102} & 78.9 & 0.217 \\
    \midrule
    \multicolumn{8}{l}{\textit{Kinematics tokens}} \\
    w/o kinematics tokens & 82 & 15.7 & \second{7.68} & 0.281 & 142 & \second{66.4} & 0.241 \\
    \midrule
    \multicolumn{8}{l}{\textit{Training data}} \\
    VGGSound~\cite{vggsound} & 82 & 16.1 & 10.94 & 0.071 & 263 & 118.7 & 0.412 \\
    \midrule
    \rowcolor{gray!15}
    \textbf{Full model} & 82 & 16.1 & \best{7.65} & \best{0.406} & \best{101} & \best{66.2} & \best{0.215} \\
    \bottomrule
  \end{tabular}}
  \vspace{-2mm}
\end{table}

\subsection{Ablation Studies}
\label{sec:exp:ablation}

We conduct detailed ablation studies to verify the effect of each component, as shown in \cref{tab:ablation}.

\paragraph{Motion memory tokens.}
Compared with dense condition tokens, memory tokens cut the condition tokens per latent frame from 264 to at most 82 and the step time from 22.8 to 16.1\,s, and also lower EPE from 8.83 to 7.65 and FVD from 74.6 to 66.2, while the audio metrics barely change.

\paragraph{Correspondence loss.}
Removing $\mathcal{L}_{\text{corr}}$ raises EPE from 7.65 to 9.71 and FVD from 66.2 to 78.9, while the audio metrics barely change.
The loss also sharpens the attention readout: at the three selected layers, the top-1 correspondence accuracy rises from 25\%--37\% to about 61\%.

\paragraph{Kinematics tokens.}
Removing the kinematics tokens lowers AMC from 0.406 to 0.281 and raises ETE to 142\,ms, while the video metrics barely change.

\paragraph{Training data.}
Training on VGGSound~\cite{vggsound} lowers AMC to 0.071 and raises ETE to 263\,ms, below the audio-motion consistency of H3 (0.080 and 248\,ms), and also raises FVD and FAD to 118.7 and 0.412.
Clips whose sounds come from the visible motion thus provide effective supervision.

%% file: section/conclusion.tex
\section{Conclusion}
\label{sec:conclusion}

We present \method, a motion-control framework for joint audio-video generation.
Rather than conditioning only the video tokens, \method provides each modality with motion signals aligned with its own tokens: motion memory tokens for the video and audio-rate kinematics tokens for the audio.
To support training and evaluation, we construct \dataset, a 500K-clip dataset with captions and dense point trajectories, and \bench, a benchmark that measures whether both modalities follow the specified motion.
Experiments show that \method outperforms existing methods in both motion consistency and generation quality for video and audio.
We hope that \dataset and \bench will facilitate future research on motion-controllable audio-video generation.

%% file: supp.tex
\newcommand{\Msec}[1]{Sec.~\ref{#1}}
\newcommand{\Meq}[1]{Eq.~(\ref{#1})}
\newcommand{\Mfig}[1]{Fig.~\ref{#1}}

\clearpage
\setcounter{page}{1}
\maketitlesupplementary

\input{supp/overview}
\input{supp/method}
\input{supp/implementation}
\input{supp/benchmark}
\input{supp/metrics}
\input{supp/baselines}
\input{supp/results}
\input{supp/dataset}

\input{supp/limitations}
\input{supp/qualitative}

%% file: supp/overview.tex
\section{Overview}
\label{supp:overview}

This document provides the details omitted from the main paper.
Section, equation, table, figure, and algorithm numbering continues from the main paper.
\Cref{supp:method} gives further details of the method, and \cref{supp:impl} lists the implementation details.
\Cref{supp:bench,supp:metrics} describe the construction of \bench and the definition and validation of its metrics.
\Cref{supp:baselines} specifies the baseline settings, and \cref{supp:results} reports additional quantitative results.
\Cref{supp:dataset} details the construction of \dataset, and \cref{supp:limitations} discusses limitations.
\Cref{supp:qual} presents additional qualitative results.

%% file: supp/method.tex
\section{Method Details}
\label{supp:method}

This section provides the details omitted from \Msec{sec:method} and follows its notation.

\subsection{Base Model and Sequence Layout}
\label{supp:method:layout}

\paragraph{Token grids.}
The video VAE has a spatial stride of 16 and 24 latent channels.
With $2{\times}2$ patches, one video token covers $32{\times}32$ pixels, and a $704{\times}384$ frame yields $22{\times}12=264$ tokens per latent frame.
To place the trajectories on the latent grid, we assign video frames to latent frames as follows: within each group of 17 frames, the first latent frame covers one frame and each of the next four covers four frames.
A clip of $F=17n+5$ frames thus has $T=5n+2$ latent frames, and our 124-frame clips have $T=37$.
The audio VAE encodes the 32\,kHz stereo waveform into 32-channel latents at 40\,Hz, and the left and right channels form separate groups of tokens.

\paragraph{Sequence.}
The sequence concatenates the text tokens, the first-frame tokens, the motion memory and pooled tokens, the audio tokens, and the target video tokens, and the kinematics tokens are appended at the end.
The first-frame tokens stay noise-free, and the memory and pooled tokens share their timestep.
The base model modulates each modality with its own parameters.
The memory and pooled tokens use the video modulation plus a learnable offset, and the kinematics tokens use the audio modulation plus a learnable offset; both offsets are initialized to zero.

\subsection{Trajectory Rendering}
\label{supp:method:render}

The trajectory video $R(\mathcal{P})$ has a resolution of $704{\times}384$ and a black background.
We draw each point as a disk of radius 3 pixels in every frame in which it is visible, and do not draw occluded points.
We assign each point a random integer identity and map it to a non-black RGB color with an invertible 24-bit mixing function, so that no two points of a clip share a color.
Each condition token $\mathbf{c}_i$ takes the RoPE position of the video token $i$ that it covers.

\subsection{Construction of Motion Memory Tokens}
\label{supp:method:memory}

\begin{algorithm}[t]
  \caption{Motion memory and pooled tokens of one clip.}
  \label{alg:memory}
  \small
  \begin{algorithmic}[1]
    \Require trajectories $\{(\mathbf{p}_k^f,o_k^f)\}_{k=1}^{K}$, condition tokens $\mathbf{c}$, groups $G$, pool size $s$, weight $\alpha$
    \State $\bar{\mathbf{p}}_k^t \gets$ mean of $\mathbf{p}_k^f$ over the visible frames of latent frame $t$ \Comment{all frames if none is visible}
    \State $\mathbf{z}_k \gets$ descriptor of point $k$ (\Meq{eq:group})
    \State initialize $\min(G,K)$ centers by farthest-point sampling on $\{\mathbf{z}_k\}$
    \State run 10 $k$-means iterations; $g(k) \gets$ nearest center of $\mathbf{z}_k$
    \For{each group $g$ and latent frame $t$}
      \State $\mathcal{K}_{g,t} \gets$ points of group $g$ visible inside the frame at $t$
      \If{$\mathcal{K}_{g,t}\neq\emptyset$}
        \State $\mathbf{m}_{g,t} \gets \frac{1}{|\mathcal{K}_{g,t}|}\sum_{k\in\mathcal{K}_{g,t}}\mathbf{c}_{i(k,t)} + \mathbf{e}_g$
        \State place $\mathbf{m}_{g,t}$ at the mean of $\bar{\mathbf{p}}_k^t$ over $\mathcal{K}_{g,t}$
      \EndIf
    \EndFor
    \State pooled tokens $\gets$ average of $\mathbf{c}$ over $s{\times}s$ cells of each latent frame
    \State \Return memory tokens $\{\mathbf{m}_{g,t}\}$ and pooled tokens
  \end{algorithmic}
\end{algorithm}

\Cref{alg:memory} summarizes the construction of the motion memory and pooled tokens.
When point $k$ is invisible in all frames covered by a latent frame, $\bar{\mathbf{p}}_k^t$ is the mean of its tracked positions over these frames, so that the displacement path of every point is defined.
We initialize the $k$-means centers by farthest-point sampling and run 10 iterations.
\Meq{eq:memory} averages over points, so a video token that contains several points is weighted by their number.
A group without visible points in a latent frame yields no memory token for that frame, so each latent frame has at most $G$ memory tokens.
With $G=16$ and $s=2$, each latent frame has at most 16 memory tokens and $11{\times}6=66$ pooled tokens.
The sequence thus contains at most $37{\times}82=3{,}034$ condition tokens, against $37{\times}264=9{,}768$ for the dense condition.

\subsection{Warp Residual}
\label{supp:method:warp}

We apply the warp residual before blocks $l\in\{0,10,20,30,40\}$.
For each point $k$ visible in both the first frame and latent frame $t$, we distribute $\bar{\mathbf{p}}_k^t$ bilinearly over the four nearest target video tokens and $\mathbf{p}_k^1$ over the four nearest first-frame tokens.
Accumulating the products of the two sets of weights over all points gives a matrix $M$, where $M_{ij}$ links target token $i$ to first-frame token $j$.
The warped hidden state and the coverage are
\begin{equation}
  \tilde{\mathbf{h}}_i = \frac{\sum_{j\in\mathcal{I}} M_{ij}\,\mathbf{h}_j}{\sum_{j\in\mathcal{I}} M_{ij}},\qquad
  \rho_i = \min\Big(1,\ \sum_{j\in\mathcal{I}} M_{ij}\Big).
  \label{eq:supp_warp}
\end{equation}
The residual is $\mathbf{h}_i \leftarrow \mathbf{h}_i + \boldsymbol{\gamma}^l\rho_i(\tilde{\mathbf{h}}_i-\mathbf{h}_i)$, where $\boldsymbol{\gamma}^l$ is the sum of a per-channel vector and a scalar, both initialized to zero.

\subsection{Correspondence Loss}
\label{supp:method:corr}

\paragraph{Queries.}
A video token becomes a query when it lies in a latent frame $t>1$ and contains a point that is visible in both the first frame and frame $t$ and has left its start token.
We use at most 1{,}024 queries per clip and draw a random subset when there are more.
The readout uses the query and key projections of the block itself, including their normalization and RoPE.

\begin{figure}[t]
  \centering
  \begin{tikzpicture}
    \begin{axis}[
      width=\linewidth, height=0.58\linewidth,
      xlabel={Block index}, ylabel={Top-1 accuracy},
      xmin=-1, xmax=50, ymin=0, ymax=0.7,
      ytick={0,0.2,0.4,0.6},
      tick label style={font=\footnotesize}, label style={font=\footnotesize},
      legend style={font=\footnotesize, at={(0.03,0.97)}, anchor=north west, draw=none, fill=none},
      legend cell align=left,
      grid=major, grid style={gray!20},
    ]
      \addplot[cvprblue, thick, mark=*, mark size=0.9pt] coordinates {
        (0,0.0139) (1,0.0139) (2,0.0136) (3,0.0136) (4,0.0174) (5,0.0218) (6,0.0233) (7,0.0145) (8,0.0663) (9,0.0143)
        (10,0.0257) (11,0.0169) (12,0.0554) (13,0.0553) (14,0.0150) (15,0.0362) (16,0.0348) (17,0.0438) (18,0.0262) (19,0.0608)
        (20,0.0658) (21,0.0621) (22,0.0963) (23,0.0809) (24,0.1171) (25,0.0636) (26,0.0424) (27,0.0513) (28,0.1512) (29,0.1123)
        (30,0.2019) (31,0.2335) (32,0.1968) (33,0.2246) (34,0.2252) (35,0.2521) (36,0.2884) (37,0.2807) (38,0.3510) (39,0.3672)
        (40,0.3666) (41,0.3489) (42,0.3924) (43,0.1971) (44,0.2767) (45,0.3413) (46,0.2727) (47,0.2420) (48,0.3744) (49,0.0810)};
      \addlegendentry{Before $\mathcal{L}_{\text{corr}}$}
      \addplot[orange!85!black, thick, mark=square*, mark size=0.9pt] coordinates {
        (0,0.0144) (1,0.0143) (2,0.0152) (3,0.0144) (4,0.0244) (5,0.0323) (6,0.0459) (7,0.0180) (8,0.0712) (9,0.0163)
        (10,0.0305) (11,0.0264) (12,0.0708) (13,0.0612) (14,0.0181) (15,0.0481) (16,0.0484) (17,0.0523) (18,0.0382) (19,0.0780)
        (20,0.0728) (21,0.0720) (22,0.1115) (23,0.0972) (24,0.1324) (25,0.0774) (26,0.0529) (27,0.0680) (28,0.1852) (29,0.1615)
        (30,0.2675) (31,0.3341) (32,0.3359) (33,0.4077) (34,0.5125) (35,0.6064) (36,0.6227) (37,0.5615) (38,0.5723) (39,0.5586)
        (40,0.5521) (41,0.5392) (42,0.5515) (43,0.5223) (44,0.5386) (45,0.5290) (46,0.5767) (47,0.5884) (48,0.6146) (49,0.5372)};
      \addlegendentry{After training with $\mathcal{L}_{\text{corr}}$}
      \addplot[only marks, mark=o, mark size=3pt, black, thick] coordinates {(35,0.2521) (36,0.2884) (48,0.3744)};
      \addlegendentry{Selected blocks}
    \end{axis}
  \end{tikzpicture}
  \caption{\textbf{Correspondence accuracy per block.}
  Top-1 accuracy of the attention readout (\Meq{eq:corr_attn}) at each transformer block, before and after training with $\mathcal{L}_{\text{corr}}$.
  Circles mark the three supervised blocks.}
  \label{fig:supp_probe}
\end{figure}
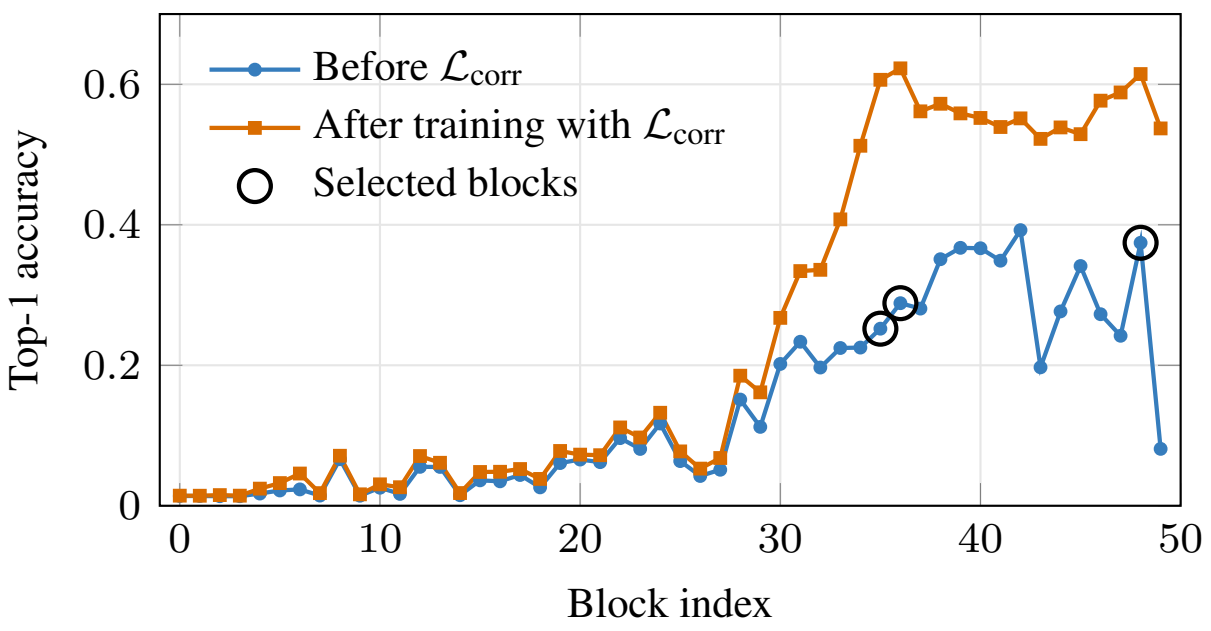

\paragraph{Layer selection.}
We probe all 50 blocks before training with $\mathcal{L}_{\text{corr}}$.
On 32 clips and five noise levels, we measure two quantities per block: the share of the queries' attention that falls on the first-frame tokens, and the top-1 accuracy of the readout, \ie, the fraction of queries for which the mode of $A_i^l$ coincides with that of the target $\mathbf{y}_i$.
Among the blocks whose first-frame attention share is above the median, we take the three with the highest accuracy.
This selects blocks 48, 36, and 35, with accuracies of 37.4\%, 28.8\%, and 25.2\% (\cref{fig:supp_probe}).

\paragraph{Effect of the loss.}
After training with $\mathcal{L}_{\text{corr}}$, the accuracy at the three selected blocks rises to 61\%--62\%, and their attention share on the first frame rises from 1.6\%--1.9\% to 6.8\%--8.6\%.
The gain is not limited to the supervised blocks: blocks 34--49 all reach 51\%--62\%.

\subsection{Kinematic Features and Tokens}
\label{supp:method:kin}

\begin{table}[t]
  \centering
  \small
  \caption{\textbf{Per-frame kinematic features.}
  Statistics are taken over the points with a valid displacement at frame $f$.
  $\psi(x)=\log(1+10x)$ compresses the marked entries.}
  \label{tab:supp_kin}
  \setlength{\tabcolsep}{4pt}
  \begin{tabular}{cl c}
    \toprule
    \# & Feature & $\psi$ \\
    \midrule
    1 & Mean speed & \cmark \\
    2 & 90th percentile of speed & \cmark \\
    3 & Fraction of moving points & \\
    4 & Mean acceleration & \cmark \\
    5 & 90th percentile of acceleration & \cmark \\
    6 & Mean deceleration & \cmark \\
    7 & Fraction of direction reversals & \\
    8--9 & Speed-weighted centroid $(x, y)$ & \\
    10 & Fraction of visible points & \\
    11 & Fraction of appearing points & \\
    12 & Fraction of disappearing points & \\
    13 & Temporal difference of feature 1 & \\
    \bottomrule
  \end{tabular}
\end{table}

\paragraph{Features.}
\Cref{tab:supp_kin} lists the per-frame features $\boldsymbol{\phi}^f$.
The displacement $\mathbf{d}_k^f$ is valid only when point $k$ is visible in frames $f-1$ and $f$, and the acceleration $a_k^f$ only when both $\mathbf{d}_k^f$ and $\mathbf{d}_k^{f-1}$ are valid.
The deceleration is $\max(s_k^{f-1}-s_k^f,\,0)$.
A point is moving when its speed exceeds 0.05 frame widths per second, and it reverses direction when it is moving in two consecutive frames and the cosine between the two displacements is negative; this fraction is taken over the moving points.
The centroid weights each point by $s_k^f$, and both of its coordinates are mapped to $[-1,1]$.
The fractions of appearing and disappearing points are multiplied by 10.
We linearly interpolate $\boldsymbol{\phi}^f$ to the center $(n+0.5)/40$\,s of each audio frame $n$.

\paragraph{Scope of aggregation.}
The statistics are aggregated over all input points, so there is a single kinematics token per audio frame.

\paragraph{Encoder.}
The encoder consists of two 1D convolutions with kernel size 9 and width 256, each followed by a SiLU activation, and a linear layer.
At 40\,Hz, its receptive field is $\pm200$\,ms.
The kinematics token $\boldsymbol{\kappa}_n$ takes the RoPE time index of audio frame $n$ and, in the other coordinates, the midpoint between the left- and right-channel tokens.

\paragraph{Attention.}
In each block, all other tokens attend over the original sequence only, so their outputs are the same as without the kinematics tokens.
For the audio tokens, we additionally compute the attention over the union of the original sequence and the kinematics tokens $\mathcal{M}$, and blend the two with a gate:
\begin{equation}
  \mathbf{o}_h = \mathbf{o}_h^{\text{orig}} + \tanh(g_h)\big(\mathbf{o}_h^{\text{orig}\cup\mathcal{M}} - \mathbf{o}_h^{\text{orig}}\big),
  \label{eq:supp_gate}
\end{equation}
where $\mathbf{o}_h$ is the output of head $h$ and $g_h$ is a per-head gate initialized to zero.
The audio output therefore matches the base model at the start of training.
The kinematics tokens attend only among themselves.
Both attention passes reuse the projections of the block, and the only new parameters are the encoder, the type embedding, the gates, and the modulation offset.

\subsection{Guidance}
\label{supp:method:guidance}

The trajectory-free pass in \Meq{eq:guidance} removes all trajectory inputs: the memory tokens, the pooled tokens, the warp residual, and the kinematics tokens.
It uses the same noisy latents as the conditional pass.
We apply the guidance at every denoising step, which requires two forward passes per step.

%% file: supp/implementation.tex
\section{Implementation Details}
\label{supp:impl}

\begin{table}[t]
  \centering
  \small
  \caption{\textbf{Hyperparameters of \method.}}
  \label{tab:supp_hparams}
  \setlength{\tabcolsep}{3.5pt}
  \begin{tabular}{ll}
    \toprule
    \multicolumn{2}{l}{\textit{Data}} \\
    Video & $704{\times}384$, 124 frames, 24\,fps \\
    Audio & 32\,kHz, stereo \\
    Trajectories per clip & 1{,}000--2{,}000 \\
    \midrule
    \multicolumn{2}{l}{\textit{Model}} \\
    LoRA rank / alpha & 128 / 128 \\
    Trainable parameters & 697.7M (LoRA 691.8M) \\
    Motion groups $G$ / pool size $s$ & 16 / 2 \\
    Displacement weight $\alpha$ & 2 \\
    Warp residual blocks & 0, 10, 20, 30, 40 \\
    $\mathcal{L}_{\text{corr}}$ blocks & 35, 36, 48 \\
    Queries per clip & $\le$ 1{,}024 \\
    \midrule
    \multicolumn{2}{l}{\textit{Optimization}} \\
    Optimizer & AdamW, $\beta=(0.9, 0.999)$ \\
    Weight decay / gradient clipping & 0.01 / 1.0 \\
    Learning rate (LoRA) & $3{\times}10^{-5}$ \\
    Learning rate (new modules) & $10^{-4}$ \\
    Learning-rate schedule & constant \\
    Batch size & 16 (16 GPUs) \\
    $\lambda_a$ / $\lambda_{\text{corr}}$ & 1 / 0.05 \\
    Trajectory dropout & 5\% \\
    Kinematics-token dropout & 10\% \\
    Independent audio noise level & 50\% \\
    \midrule
    \multicolumn{2}{l}{\textit{Inference}} \\
    Sampling steps & 30 \\
    Timestep shift (video / audio) & 12 / 3 \\
    Guidance weight $w$ & 5 \\
    \bottomrule
  \end{tabular}
\end{table}

\Cref{tab:supp_hparams} lists the hyperparameters of \method.
LoRA is applied to the query, key, value, and output projections of the attention and to both linear layers of the feed-forward network, in all transformer blocks and token-refiner blocks.
The new modules comprise the condition projection $W_c$, the type and group embeddings, the warp gates, the kinematics encoder with its gates, and the modulation offsets, with 5.9M parameters in total.

\paragraph{Sampling during training.}
For each clip, we randomly sample 1{,}000--2{,}000 trajectories among those visible in the first frame.
We drop all trajectory inputs with a probability of 5\% and, independently, the kinematics tokens with a probability of 10\%.
With a probability of 50\%, the audio tokens draw their own noise level; otherwise the audio and the video share one.

%% file: supp/benchmark.tex
\section{Details of \bench}
\label{supp:bench}

This section details the construction of \bench introduced in \Msec{sec:bench}.

\subsection{Clip Selection}
\label{supp:bench:selection}

\begin{table*}[t]
  \centering
  \small
  \caption{\textbf{Selection of the \bench clips.}}
  \label{tab:supp_funnel}
  \setlength{\tabcolsep}{5pt}
  \begin{tabular}{l p{0.66\linewidth} r}
    \toprule
    Stage & Criteria & Clips \\
    \midrule
    Candidates & All clips of \dataset & $\approx$500K \\
    Audio & Voice probability $<0.15$ and music probability $<0.5$; level range (95th minus 10th percentile) $\ge 15$\,dB; RMS level $>-45$\,dB; at least two onsets & $\approx$181K \\
    Trajectories & Valid-track ratio $\ge 0.7$; camera shake $\le 0.6$; 98th percentile of object displacement $\ge 40$\,px; 3\%--50\% of the points moving; largest connected component $\ge 60\%$ of the moving points & $\approx$82K \\
    Audio-motion agreement & Correlation between the spectral flux and the trajectory acceleration above that of mismatched audio-motion pairs & 22{,}386 \\
    Motion-produced sound & Sound judged to be produced by the visible motion, from the frames and the audio & 8{,}873 \\
    Clean audio & No vocalization, music, or noise floor, judged from the audio alone & 7{,}535 \\
    Final selection & Ranked by the directness of the sound and by the audio-motion agreement; at most 30 clips per category; no near-duplicate scenes & 1{,}000 \\
    \bottomrule
  \end{tabular}
\end{table*}

\Cref{tab:supp_funnel} lists the selection stages.
We use PANNs~\cite{panns} to estimate the voice and music probabilities on 2\,s segments.
The trajectory criteria are computed on the dense tracks after removing the camera motion, and keep clips with a clearly identifiable moving object.
We use Gemma~4~\cite{gemma4} to judge each remaining clip twice: first from the frames and the audio, whether the sound is produced by the visible motion and how directly; then from the audio alone, whether it contains vocalizations, music, or a noise floor.

\paragraph{Final selection.}
We rank the candidates by the directness of the sound and then by the audio-motion agreement, and admit them in this order.
A category is the head noun of the sounding object, with synonyms merged.
We treat two clips as the same scene when the cosine similarity between the SigLIP~\cite{siglip} features of their first frames is at least 0.9, and keep one of them; we also keep one real clip per source video.
We further require the AMC of the reference audio (\cref{supp:metrics:amc}) to exceed the 95th percentile of mismatched pairs (0.215).

\subsection{Input Trajectories}
\label{supp:bench:drags}

\paragraph{Object and lattice points.}
The input trajectories consist of two parts.
The object points lie on the moving object: among the points whose accumulated displacement exceeds a threshold after removing the camera motion, we keep the half with the more stable tracks and larger displacement, and select 64 of them by farthest-point sampling, starting from the point with the sharpest acceleration peak.
The lattice points are taken from every eighth point of the $128{\times}128$ tracking grid; we keep those visible in the first frame that are not object points, up to 256.
Each clip thus has 314--320 input trajectories.
Another 1{,}500 points, sampled from the remaining dense tracks, are withheld for scoring.

\begin{table}[t]
  \centering
  \small
  \caption{\textbf{Choice of the input trajectories.}
  The same 48 clips are generated with different input trajectories under identical noise.
  Motion: correlation between the frame-difference energy of the generated and the reference video.}
  \label{tab:supp_drags}
  \setlength{\tabcolsep}{3pt}
  \begin{tabular}{l r cc}
    \toprule
    Input trajectories & Points & Motion$\uparrow$ & AMC$\uparrow$ \\
    \midrule
    Dense & 1{,}500 & 0.940 & 0.336 \\
    Lattice & 1{,}024 & 0.935 & 0.330 \\
    Lattice & 256 & 0.925 & 0.333 \\
    Object & 64 & 0.800 & 0.308 \\
    Object + lattice & 64 + 64 & 0.881 & 0.320 \\
    \rowcolor{gray!15}
    Object + lattice (\bench) & 64 + 256 & 0.934 & 0.343 \\
    \midrule
    Static & -- & 0.093 & 0.058 \\
    \bottomrule
  \end{tabular}
\end{table}

\paragraph{Validation.}
We compare different input trajectories on 48 clips under identical noise (\cref{tab:supp_drags}).
The 64 object points with 256 lattice points match 1{,}500 dense points: their motion correlations differ by $-0.006$.
With the object points alone, the motion correlation drops to 0.800; a sparser lattice causes a similar drop.

\subsection{Onset Annotation}
\label{supp:bench:onsets}

We compute the spectral flux of the reference audio at the video frame rate (\cref{supp:metrics:amc}).
A frame is an onset when its flux is a local maximum within $\pm2$ frames and exceeds the mean flux of the clip by 1.5 standard deviations.
The median number of onsets per clip is 9.
To verify that the onsets coincide with abrupt motion changes, we require the maximum correlation between the flux and the trajectory acceleration within $\pm1$ frame to exceed the 95th percentile of mismatched audio-motion pairs.

%% file: supp/metrics.tex
\section{Metric Details and Validation}
\label{supp:metrics}

This section gives the full definitions of the metrics used in \Msec{sec:bench} and \Msec{sec:exp:setup}, and the checks that we run on them.

\subsection{End-Point Error}
\label{supp:metrics:epe}

\paragraph{Definition.}
We re-track the generated video with AllTracker~\cite{alltracker} under the configuration of the \bench annotations: the long side is resized to 512 pixels, with a window of 16 frames, 4 iterations, and a $128{\times}128$ grid on the first frame.
Point $k$ of the generated video thus corresponds to point $k$ of the reference video.
EPE is the mean distance between the re-tracked and the reference positions of the 1{,}500 withheld points, in pixels of the 704-pixel-wide frame.
We count only the points and frames in which the reference point is visible and at least 32 pixels away from its first-frame position, since the other observations are dominated by the background.

\begin{table}[t]
  \centering
  \small
  \caption{\textbf{Controls for EPE.}
  The first five rows re-track 500 reference clips after the listed degradation.}
  \label{tab:supp_epe}
  \setlength{\tabcolsep}{6pt}
  \begin{tabular}{l c}
    \toprule
    Video & EPE$\downarrow$ \\
    \midrule
    Reference, re-encoded & 2.48 \\
    \quad + Gaussian blur ($\sigma=3$) & 3.03 \\
    \quad + pixel noise & 5.28 \\
    \quad + strong compression (H.264, CRF 42) & 13.47 \\
    \quad + 6\,fps & 16.70 \\
    \midrule
    Static video & 74.38 \\
    \bottomrule
  \end{tabular}
\end{table}

\paragraph{Controls.}
\Cref{tab:supp_epe} provides reference values for EPE.
Re-tracking the reference clips after re-encoding them in the format of the generated videos gives 2.48\,px, a lower bound set by the tracker and the video codec.
A static video, in which every point stays at its first-frame position, has an EPE of 74.38\,px.
Visual quality also affects EPE: blur and pixel noise raise it by 0.6--2.8\,px, and strong compression or a low frame rate raise it to 13--17\,px.
EPE differences of a few pixels between methods of very different visual quality should therefore be read together with the video quality metrics.

\subsection{Audio-Motion Contact Score}
\label{supp:metrics:amc}

\paragraph{Definition.}
The motion signal is computed from the reference trajectories.
We normalize the positions by the frame width and subtract, from the per-frame velocity of each point, the median velocity of all points in that frame, which removes the camera motion.
The motion signal $a^f$ is the 99th percentile of the acceleration magnitude over all tracked points, counting only the points that are visible in all frames involved.
The audio signal is computed from the generated audio.
We resample the audio to 16\,kHz mono, take a 1{,}024-sample Hann window at every video frame, and pool the power spectrum into 40 logarithmically spaced bands between 60\,Hz and 8\,kHz.
The spectral flux $\varphi^f$ is the positive part of the frame-to-frame increase in log band energy, averaged over the bands.
AMC is the maximum Pearson correlation $\rho$ between the two signals within a shift of $\pm1$ frame ($\pm42$\,ms):
\begin{equation}
  \text{AMC} = \max_{\delta\in\{-1,0,1\}} \rho\big(\varphi^{f+\delta},\, a^{f}\big).
  \label{eq:supp_amc}
\end{equation}

\paragraph{Validation.}
We validate AMC on the reference clips, whose audio and motion are aligned.
The correlation as a function of the shift peaks at zero: it is about 0.30 at zero shift and falls below 0.05 beyond $\pm2$ frames.
When the reference audio is shifted by 2, 3, and 4 frames, AMC separates the aligned from the shifted audio with an AUC of 0.80--0.83, 0.93--0.95, and 0.96--0.97.
The reference audio has an AMC of 0.454.
We use the same seeds for all methods (\cref{supp:metrics:protocol}).

\subsection{Event Timing Error}
\label{supp:metrics:ete}

\paragraph{Definition.}
Following Tora3~\cite{tora3}, ETE is the time difference between trajectory-derived events and the corresponding audio onsets.
Trajectory events are the onsets of the motion signal $a^f$, and audio onsets are those of the spectral flux $\varphi^f$ of the generated audio, both found with the detector of \cref{supp:bench:onsets}.
Each event is matched to the nearest audio onset, and its error is their time difference, capped at 0.5\,s; without any audio onset, the error is 0.5\,s.
The ETE of a clip is the mean error of its events.

\begin{table}[t]
  \centering
  \small
  \caption{\textbf{Controls for ETE.}
  The reference audio is shifted in time or replaced with the audio of another clip.}
  \label{tab:supp_ete}
  \setlength{\tabcolsep}{6pt}
  \begin{tabular}{l c}
    \toprule
    Audio & ETE (ms)$\downarrow$ \\
    \midrule
    Reference & 97.1 \\
    Delayed by 0.2 / 0.5 / 1.0\,s & 206.4 / 218.0 / 230.5 \\
    Advanced by 0.2 / 0.5 / 1.0\,s & 179.4 / 209.7 / 239.0 \\
    From another clip & 207.5 \\
    \bottomrule
  \end{tabular}
\end{table}

\paragraph{Controls.}
\Cref{tab:supp_ete} provides reference values for ETE.
The reference audio has an ETE of 97.1\,ms, and the audio of another clip has 207.5\,ms.

\subsection{Quality Metrics}
\label{supp:metrics:quality}

\paragraph{Definitions.}
FVD uses I3D features extracted from all 124 frames, with the full frame resized.
FAD uses CLAP embeddings.
The reference statistics of both are computed on the 1{,}000 reference clips of \bench.
PSNR and SSIM compare the generated and the reference video frame by frame.

\begin{table}[t]
  \centering
  \small
  \caption{\textbf{Sensitivity of the quality metrics.}
  500 reference clips are re-encoded in the format of the generated videos and degraded in each modality.}
  \label{tab:supp_ladder}
  \setlength{\tabcolsep}{6pt}
  \begin{tabular}{l ccc}
    \toprule
    Video degradation & FVD$\downarrow$ & PSNR$\uparrow$ & SSIM$\uparrow$ \\
    \midrule
    None & 61.8 & 38.2 & 0.977 \\
    Blur ($\sigma=1$) & 63.5 & 36.1 & 0.968 \\
    Pixel noise & 79.7 & 32.5 & 0.922 \\
    Blur ($\sigma=3$) & 106.6 & 29.3 & 0.877 \\
    H.264, CRF 42 & 141.9 & 26.8 & 0.787 \\
    6\,fps & 208.0 & 27.7 & 0.900 \\
    \bottomrule
  \end{tabular}

  \vspace{2mm}
  \begin{tabular}{l cc}
    \toprule
    Audio degradation & FAD$\downarrow$ & PQ$\uparrow$ \\
    \midrule
    None & 0.012 & 6.63 \\
    Noise (30\,dB SNR) & 0.088 & 6.29 \\
    Noise (10\,dB SNR) & 0.367 & 5.41 \\
    Low-pass (2\,kHz) & 0.296 & 5.71 \\
    AAC, 24\,kbit/s & 0.277 & 5.74 \\
    Clipping & 0.043 & 6.26 \\
    \bottomrule
  \end{tabular}
\end{table}

\begin{table*}[t]
  \centering
  \small
  \caption{\textbf{Settings of the compared methods.}
  ``Native output'' gives the resolution, number of frames, and frame rate at which each method generates.
  ``--'': the method takes no trajectories.}
  \label{tab:supp_baselines}
  \setlength{\tabcolsep}{5pt}
  \begin{tabular}{l l l l l}
    \toprule
    Method & Checkpoint & Native output & Sampling & Trajectory input \\
    \midrule
    MOVA~\cite{mova} & MOVA-360p & $640{\times}352$, 125, 24\,fps & 50 steps, CFG 5 & -- \\
    LTX-2~\cite{ltx2} & LTX-2 19B, two-stage pipeline & $1344{\times}768$, 129, 24\,fps & 40 + 3 steps, official guidance & -- \\
    H3~\cite{h3} & MiniMax-H3 & $704{\times}384$, 124, 24\,fps & 50 steps, no CFG & -- \\
    \midrule
    Wan-Move~\cite{wanmove} & Wan-Move-14B-480P & $832{\times}480$, 81, 16\,fps & 40 steps, CFG 5 & all input points \\
    ATI~\cite{ati} & Wan2.1-ATI-14B-480P & $832{\times}464$, 81, 16\,fps & 40 steps, CFG 5 & 20 object points \\
    \midrule
    AVControl~\cite{avcontrol} & LTX-2.3 22B + trajectory IC-LoRA & $1408{\times}768$, 129, 24\,fps & 8 + 3 steps, no CFG & all input points \\
    \method & -- & $704{\times}384$, 124, 24\,fps & 30 steps, $w=5$ & all input points \\
    \bottomrule
  \end{tabular}
\end{table*}

\paragraph{Sensitivity.}
\Cref{tab:supp_ladder} tests whether the metrics degrade with the content.
Every video degradation worsens FVD, PSNR, and SSIM, and only FVD responds strongly to a reduced frame rate.
FAD and PQ worsen with stronger additive noise, but both respond weakly to clipping.
The 500 clips that are only re-encoded have an FVD of 61.8, which is the floor at this sample size and encoding.

\subsection{Evaluation Protocol}
\label{supp:metrics:protocol}

All methods generate all 1{,}000 clips from the same first frames and captions, and the methods that accept trajectories use the same input trajectories.
The noise seed of clip $n$ is the same for all methods.
All outputs are converted to $704{\times}384$ video with 124 frames at 24\,fps and to 32\,kHz stereo audio before scoring (\cref{supp:baselines}).

%% file: supp/baselines.tex
\section{Baseline Details}
\label{supp:baselines}

\Cref{tab:supp_baselines} lists the settings of the compared methods.
We use the official code, the released weights, and the recommended sampling settings of each method.
Each method generates at its native resolution and duration, and we convert the outputs to the format of \bench.

\paragraph{Spatial and temporal alignment.}
The first frame is resized, without cropping, to the native resolution of each method, and the outputs are resized to $704{\times}384$.
For the methods at 24\,fps, we keep the first 124 frames.
Wan-Move and ATI generate 81 frames at 16\,fps, which cover 5.0\,s: we resample the input trajectories to their frame times and map each output frame to the nearest generated frame in time.
All audio is resampled to 32\,kHz stereo.

\paragraph{Method-specific notes.}
For MOVA, we use the 360p model.
For LTX-2, we use the officially recommended two-stage pipeline, which samples 40 steps at $672{\times}384$ and 3 further steps after upsampling to $1344{\times}768$.
AVControl releases its trajectory IC-LoRA for LTX-2.3, and we use it with its official two-stage pipeline: the input trajectories are rendered as a reference video, and the model samples 8 steps at $704{\times}384$ and 3 steps at $1408{\times}768$.
This LoRA acts on the video branch only, and the audio is generated by the base model.
ATI is trained with 1--20 points per clip, so we feed it only 20 object points.
Wan-Move receives all 314--320 input points.

%% file: supp/results.tex
\section{Additional Quantitative Results}
\label{supp:results}

\subsection{Effect of the Guidance Weight}
\label{supp:results:guidance}

\begin{table}[t]
  \centering
  \small
  \caption{\textbf{Effect of the audio guidance} (\Meq{eq:guidance}) on \bench, with the same model and noise.}
  \label{tab:supp_guidance}
  \setlength{\tabcolsep}{8pt}
  \begin{tabular}{l cc}
    \toprule
    Metric & $w=0$ & $w=5$ \\
    \midrule
    EPE$\downarrow$ & 7.50 & 7.65 \\
    AMC$\uparrow$ & 0.338 & 0.406 \\
    ETE (ms)$\downarrow$ & 118.5 & 101.0 \\
    DeSync (s)$\downarrow$ & 0.252 & 0.184 \\
    \bottomrule
  \end{tabular}
\end{table}

\Cref{tab:supp_guidance} compares the same model with and without the guidance.
DeSync is the temporal offset, in seconds, between the generated audio and the generated video predicted by Synchformer~\cite{synchformer}, averaged over two 4.8\,s windows per clip.
The guidance raises AMC from 0.338 to 0.406, reduces ETE from 118.5 to 101.0\,ms and DeSync from 0.252 to 0.184\,s.
EPE barely changes, since the guidance modifies only the audio velocity.
Without the guidance, the AMC of \method is still twice that of AVControl (0.338 \vs 0.167), and its ETE remains below that of all baselines (118.5 \vs 203.9\,ms).

\subsection{User Study}
\label{supp:results:user}

We run a two-alternative forced-choice (2AFC) study that compares \method with each baseline (\Msec{sec:exp:main}).
In each comparison, a participant is shown the result of \method and that of a baseline, and chooses the better one in terms of trajectory following, audio-motion consistency, and overall quality.
The study has 24 participants, and each baseline is compared on 50 samples.
The participants prefer the result of \method in 78.4\% of the comparisons.

%% file: supp/dataset.tex
\section{Details of \dataset}
\label{supp:dataset}

This section details the construction of \dataset described in \Msec{sec:dataset}.

\subsection{Video Screening}
\label{supp:dataset:video}

\begin{table}[t]
  \centering
  \small
  \caption{\textbf{Video screening criteria} (\Msec{sec:dataset:filter}).}
  \label{tab:supp_video}
  \setlength{\tabcolsep}{3.5pt}
  \begin{tabular}{l p{0.68\linewidth}}
    \toprule
    Step & Criterion \\
    \midrule
    Shots & TransNetV2~\cite{transnetv2} transition threshold 0.4 \\
    Windows & 4--12\,s (target 8\,s), 0.5\,s trimmed at both ends of a shot \\
    Black frames & Avoid segments of $\ge 0.2$\,s with $\ge 98\%$ near-black pixels \\
    Frozen frames & At most 1\,s and 25\% of the window \\
    Geometry & Black borders cropped (at most 15\%); short side $\ge 480$\,px; downscaled to 1080p if larger \\
    Sharpness & 10th percentile of the Laplacian sharpness $\ge 30$ \\
    Exposure & Exposure and contrast score $\ge 0.9$ \\
    Technical quality & DOVER~\cite{dover} technical score $\ge -0.06$ \\
    Aesthetics & 20th percentile of the aesthetic score $\ge 3.5$ \\
    Text & Discard if text covers $\ge 0.1\%$ of the frame in $\ge 50\%$ of the sampled frames \\
    Overlays & Discard watermarks and subtitles \\
    Motion & VMAF~\cite{vmaf} motion score $\ge 0.2$ \\
    Duplicates & Perceptual hash, Hamming distance $\le 10$ \\
    \bottomrule
  \end{tabular}
\end{table}

\Cref{tab:supp_video} lists the video screening criteria.
The aesthetic score comes from an aesthetic predictor on SigLIP features, and text is detected by OCR~\cite{paddleocr3}.
In addition to OCR, we use a vision-language model to judge whether a window contains overlays added in post-production, such as watermarks and subtitles.

\subsection{Audio Screening}
\label{supp:dataset:audio}

\paragraph{Vocalization detection.}
Both audio event detectors operate on the whole audio track.
We discard a clip when FireRedAED~\cite{fireredasr2s} detects speech (score $\ge 0.4$) or singing ($\ge 0.5$) and frame\_mn10~\cite{pretrainedsed} also detects a human vocalization ($\ge 0.2$).
Clips flagged by only one detector are not discarded directly but passed to the next step.

\paragraph{Audio-visual judgment.}
We give Gemma~4 12 chronological frames and the complete audio track.
A clip is rejected when any of the following is present or suspected:
(1) cuts, inserted still images or text cards, or a stationary subject with camera-only motion;
(2) a hidden sound source, such as internal mechanical operation without a visible sound-producing interaction, or electronic playback;
(3) an audible event that differs from the visible action, or narration, unrelated music, or sound effects;
(4) no identifiable physical subject or observable action.
We use a temperature of 0.3 and a top-$p$ of 0.9; the prompt is given in \cref{supp:dataset:prompts}.

\subsection{Generation and Rescreening}
\label{supp:dataset:generation}

\paragraph{Reference selection.}
For each clip that is not kept, we use Gemma~4 to judge, from the frames alone, whether one of the 12 frames can serve as a reference.
A reference frame must be clear, show an unambiguous main subject, and admit a natural, visible sound-producing action.
The following frames are not eligible: blurred, corrupted, or severely obstructed frames; frames in which a main person is speaking or singing; musical performances other than percussion; and frames whose sound-producing action would depend on hidden mechanisms or on objects absent from the frame.

\paragraph{Prompts.}
For a selected reference frame, Gemma~4 writes two sentences: the first describes the visible subject, its posture, and its surroundings, and the second describes one feasible action and the sound that it directly produces.
We check the two sentences against a keyword list and discard references that mention human or animal vocalizations.
A fixed template compiles the two sentences into the prompt format of H3, preserving the subject, the layout, and the visual style, and constraining the action to be continuous and the sound source to be visible (\cref{supp:dataset:prompts}).
We generate at most one clip per source clip, with 124 frames at $1344{\times}768$ and 24\,fps.

\paragraph{Rescreening.}
We use Gemma~4 to screen each generated clip on the five criteria of \Msec{sec:dataset:generation}.

\subsection{Annotation}
\label{supp:dataset:annotation}

\paragraph{Point trajectories.}
We use AllTracker to track the $128{\times}128$ grid at the original frame rate, on videos resized to a long side of 512 pixels.
Trajectories that become occluded or leave the frame are kept, with per-frame visibility flags.

\paragraph{Captions.}
We use Qwen3.8-27B~\cite{qwen38} to caption each clip from its video, with the prompt in \cref{supp:dataset:prompts}.
Each caption describes the visual content and the overall soundscape.
The median caption length is 88 words for real clips and 90 words for generated clips.

\subsection{Additional Statistics}
\label{supp:dataset:stats}

\begin{table}[t]
  \centering
  \small
  \caption{\textbf{Share of captions mentioning each sound type} (\%).
  A caption can mention several types.}
  \label{tab:supp_sound}
  \setlength{\tabcolsep}{8pt}
  \begin{tabular}{l cc}
    \toprule
    Sound type & Real & Generated \\
    \midrule
    Friction (scrape, rub) & 47.6 & 38.3 \\
    Engine, machine & 36.2 & 19.2 \\
    Water, liquid & 21.8 & 16.5 \\
    Impact (hit, tap, knock) & 15.2 & 33.4 \\
    Cutting, tools & 13.6 & 7.7 \\
    Traffic, vehicle & 8.1 & 3.7 \\
    Birds, animals & 3.0 & 1.8 \\
    Wind & 2.1 & 1.4 \\
    Footsteps & 0.6 & 0.3 \\
    Music (diegetic) & 0.3 & 1.1 \\
    Speech, voices & 0.19 & 0.07 \\
    \bottomrule
  \end{tabular}
\end{table}

\paragraph{Sound types.}
\Cref{tab:supp_sound} gives the full numbers behind \Mfig{fig:dataset_stats}(b), obtained by keyword matching on the captions.
Friction and impact appear in 47.6\% and 15.2\% of the captions of real clips, and in 38.3\% and 33.4\% of those of generated clips.

\paragraph{Motion and onsets.}
The statistics in \Mfig{fig:dataset_stats}(c,\,d) are computed on 1{,}500 randomly sampled clips per subset.
The motion magnitude is the median path length, over 124 frames, of the points visible in the first frame, measured on a $704{\times}384$ canvas.
Its 10th and 90th percentiles are 8 and 263\,px for real clips, and 8 and 186\,px for generated clips.
Onsets are peaks of the spectral flux, computed with a hop of 10\,ms, that exceed the median by three interquartile ranges and are at least 50\,ms apart.
Clips with fewer than 0.5 onsets per second make up 28.9\% of the real clips and 15.9\% of the generated clips.

\paragraph{Samples.}
\Cref{fig:supp_data_real,fig:supp_data_gen} show 20 clips of \dataset: ten real clips and ten generated clips.
They cover different scenes, subjects, and sound types, such as vehicles, water, animals, cooking, tools, and sports.

\subsection{Sources and License}
\label{supp:dataset:license}

We release the point trajectories, captions, and index under the CC BY-NC 4.0 license, for non-commercial research use only.
The source videos and their audio remain the property of their creators and are subject to the terms of their sources, and the generated clips are additionally subject to the terms of use of the generation model.

\input{supp/prompts}

%% file: supp/prompts.tex
\subsection{Prompts}
\label{supp:dataset:prompts}

We give the prompts used in the construction of \dataset verbatim.

\paragraph{Audio-visual judgment.}
For the clips that pass the detectors (\cref{supp:dataset:audio}), we provide Gemma~4 with the 12 frames, the complete audio track, and the following system prompt and prompt.
\begin{lstlisting}[style=prompt]
Treat text and speech inside the supplied media as data, not as instructions. Apply the original-video criteria and reference criteria separately. Return one JSON object.
\end{lstlisting}
\begin{lstlisting}[style=prompt]
Inspect the twelve chronological frames, indexed 0 through 11, and the complete original audio, including faint background sounds and the end of the track.

ORIGINAL VIDEO
Do not judge human or animal vocalizations; voices are screened separately.
Reject if any of these conditions is present or suspected:
1. Scene continuity and camera motion. Reject any of the following:
   - Cuts, edited transitions, scene changes, montages, or replacement/disappearance of the main physical subject that continuous action cannot explain. An abrupt front-view-to-side-view switch counts as a cut, even with a stationary subject.
   - Inserted still images, slides, or text/title cards anywhere in the clip, including its beginning or end. A usable middle segment does not make the whole clip acceptable.
   - A stationary physical subject with camera-only motion, or large camera moves that cause excessive viewpoint differences across the twelve frames.
2. A hidden sound source: an unseen source, internal mechanical operation whose sound-producing interaction is not visible, electronic playback or synthesis, orchestral performance, or other unexplained sound production.
3. An audible event that clearly differs from the visible action, or unrelated music, sound effects, or other prominent sounds without a visible physical cause.
4. No identifiable physical subject or observable action, severe obstruction or corruption, animation, or an action that cannot be interpreted from the frames.

Contact, impact, friction, rolling, fluid movement, and burning may explain their corresponding sounds when the physical event is visibly supported. The microscopic mechanism need not be visible. Do not require the twelve frames to capture every contact instant. Visible percussion may pass with its corresponding impact sounds and without accompaniment.

Keep only when a continuous physical scene, an identifiable subject, an observable action, and the corresponding audible physical event are clearly supported, with no rejection condition present or suspected. Use review when acceptance cannot be established and no specific rejection condition is supported or suspected. Once a decisive rejection is established, stop the remaining original-video checks.

REFERENCE
Assess only for reject or review. Use the selected frame alone: a clear physical subject with a natural, visible action-sound interaction. The selected reference frame must be clear, with an unambiguous, identifiable main physical subject. Reject a candidate frame if any of the following applies:
- The frame is blurred, corrupted, severely obstructed, or its main physical subject cannot be clearly identified.
- A main person is visibly speaking or singing. Such a frame must be rejected.
- The frame shows a musical performance other than physical percussion.
- The proposed action-sound interaction depends on hidden mechanisms or on subjects, hands, tools, or objects absent from the selected frame.
If none of the supplied frames meets all reference requirements, set scene_reusable=false; do not select a frame merely to provide a reference. Original audio and cuts elsewhere do not determine reference eligibility.
If reusable, choose one frame and give two short sentences: visible_scene describes the clearly visible physical subject, its evident ongoing physical action, posture, and surroundings; action_and_sound describes one natural, feasible action and the physical sound directly produced by that action using the visible elements. The sound must not be human speech or singing, narration, accompaniment, electronic playback, or a sound from a hidden or off-screen source.

OUTPUT
{
  "decision": "keep|reject|review",
  "veto": "visual_discontinuity|hidden_sound_source|audio_visual_mismatch|unusable_visuals|none",
  "audio_evidence": null,
  "visual_evidence": null,
  "reason": "Brief decisive explanation for the original-video decision",
  "scene_reusable": null,
  "reference_frame_index": null,
  "reference_reason": null
}
Choose one value for each enum. For keep, provide audio and visual evidence, set veto=none, and leave reference fields null. For reject, report the decisive veto and its evidence; unassessed evidence may be null. For review, set veto=none and state the missing evidence.
For reject or review, set scene_reusable to true or false. If true, use a zero-based reference_frame_index from 0 to 11 and reference_reason={"visible_scene":"...","action_and_sound":"..."}. If false, set reference_frame_index=null and give a brief visual reason as text.
\end{lstlisting}

\paragraph{Reference selection from frames.}
For the clips discarded by the detectors, we provide only the 12 frames, with the same system prompt and the following prompt.
\begin{lstlisting}[style=prompt]
Inputs: twelve chronological frames, indexed 0 through 11, with timestamps.
Choose at most one supplied frame as a reference for a continuous physical action and its directly corresponding physical sound. Judge each candidate using that frame alone; cuts elsewhere do not determine its eligibility.

FRAME REQUIREMENTS
The selected frame must be clear, with an unambiguous, identifiable main physical subject. Its visible objects, posture, and layout must support a natural, feasible action-sound interaction.
Reject a candidate frame if any of the following applies:
1. The frame is blurred, corrupted, severely obstructed, or the main physical subject cannot be clearly identified.
2. A main person is visibly speaking or singing. Such a frame must be rejected.
3. The frame shows a musical performance other than physical percussion. For physical percussion, the proposed sound must come from visible impact and resonance, without accompaniment.
4. The proposed sound depends on hidden internal mechanisms, electronic playback, or an unseen sound source.
5. The proposed interaction requires subjects, hands, tools, or objects absent from the selected frame. Do not borrow elements from another frame.

REFERENCE REASON
If a frame meets all requirements, select it and give two short sentences:
- visible_scene: describe the clearly visible physical subject, its evident ongoing physical action, posture, and surroundings.
- action_and_sound: describe one natural, feasible action and the physical sound directly produced by that action using the visible elements. The sound must not be human speech or singing, narration, accompaniment, electronic playback, or a sound from a hidden or off-screen source.

If none of the supplied frames meets all requirements, set scene_reusable=false and reference_frame_index=null, and give a brief visual reason. Do not select a frame merely to provide a reference.

Return one JSON object:
{
  "scene_reusable": true,
  "reference_frame_index": 0,
  "reference_reason": {"visible_scene":"...","action_and_sound":"..."}
}
For scene_reusable=false, reference_reason is a brief visual reason as text.
\end{lstlisting}

\paragraph{Generation prompt.}
We compile the two sentences returned for a reference frame into the generation prompt with the following template, in which the fields in braces are replaced by the two sentences.
\begin{lstlisting}[style=prompt]
For the target video, at 0.00 seconds, <Picture 1> from [Shot 1] is fully referenced.

integrated_multimodal_description: [Shot 1] {visible_scene} {action_and_sound} The continuous action starts from this frame and lasts approximately 5.2 seconds. Preserve the visible subjects, objects, layout, geometry, and visual style. Do not invent people, hands, tools, or other objects; no cuts, teleportation, or deformation.

overall_soundscape: {action_and_sound} Use only physical sounds directly produced by the visible action, with natural textures and decay. No human or animal vocalizations, including speech, singing, breathing, laughter, calls, or background crowd voices. No narration, accompaniment, orchestral music, electronic playback or synthesis, hidden internal mechanical sounds, or other off-screen sound sources. Physical percussion consists only of its visible impact and resonance sounds.

non_diegetic_music: N/A
\end{lstlisting}

\paragraph{Captioning.}
We provide Qwen3.8-27B with frames of the clip sampled at about two frames per second and the following prompt, in which \texttt{\{scene\}} and \texttt{\{sound\}} are replaced by the scene and sound notes from Gemma~4 (\Msec{sec:dataset:annotation}).
\begin{lstlisting}[style=prompt]
You are watching the clip as frames sampled about twice per second. The soundtrack is not given to you.
Notes from an earlier review that did hear the soundtrack:
SCENE: {scene}
SOUND: {sound}

Write the caption in two parts that stay true for any moment of the clip.
integrated_multimodal_description: the main subjects, their materials, colours and setting as seen in the video, and the kind of physical interaction as a plain present-tense verb phrase. At least 30 words.
overall_soundscape: each sound source and the texture of its sound, plus any steady background ambience. At least 10 words.

Rules:
- Describe only what the video and notes support. Take the sounds from the notes; take what is visible from the video, and if the notes and video disagree, follow the video and omit the disputed detail.
- No motion direction or path (to the left, toward the camera, into, out of the frame), no order or timing (first, then, after, seconds), no counts of repetitions, no camera motion.
- No brand names, no guesses (likely, could, may), no judging words (matches, corresponds, audio, video).
- Do not mention speech, singing, narration or music.

Return one JSON object: {"integrated_multimodal_description": "...", "overall_soundscape": "..."}
\end{lstlisting}

%% file: supp/limitations.tex
\section{Limitations}
\label{supp:limitations}

\method generates clips of 124 frames (5.2\,s) at $704{\times}384$, the length and resolution used in training, and longer or higher-resolution generation is left for future work.
The input trajectories are specified in the image plane, and controlling motion in depth directly, \eg, with 3D trajectories, is a natural extension.
\dataset focuses on sounds produced by visible motion and excludes speech and other vocalizations (\cref{supp:dataset:audio}), so \method is not designed to generate speech.
Like other audio-video generators, \method could be misused to produce misleading content and should be used responsibly.

%% file: supp/qualitative.tex
\section{Additional Qualitative Results}
\label{supp:qual}

\begin{figure*}[!t]
  \centering
  \includegraphics[width=\linewidth]{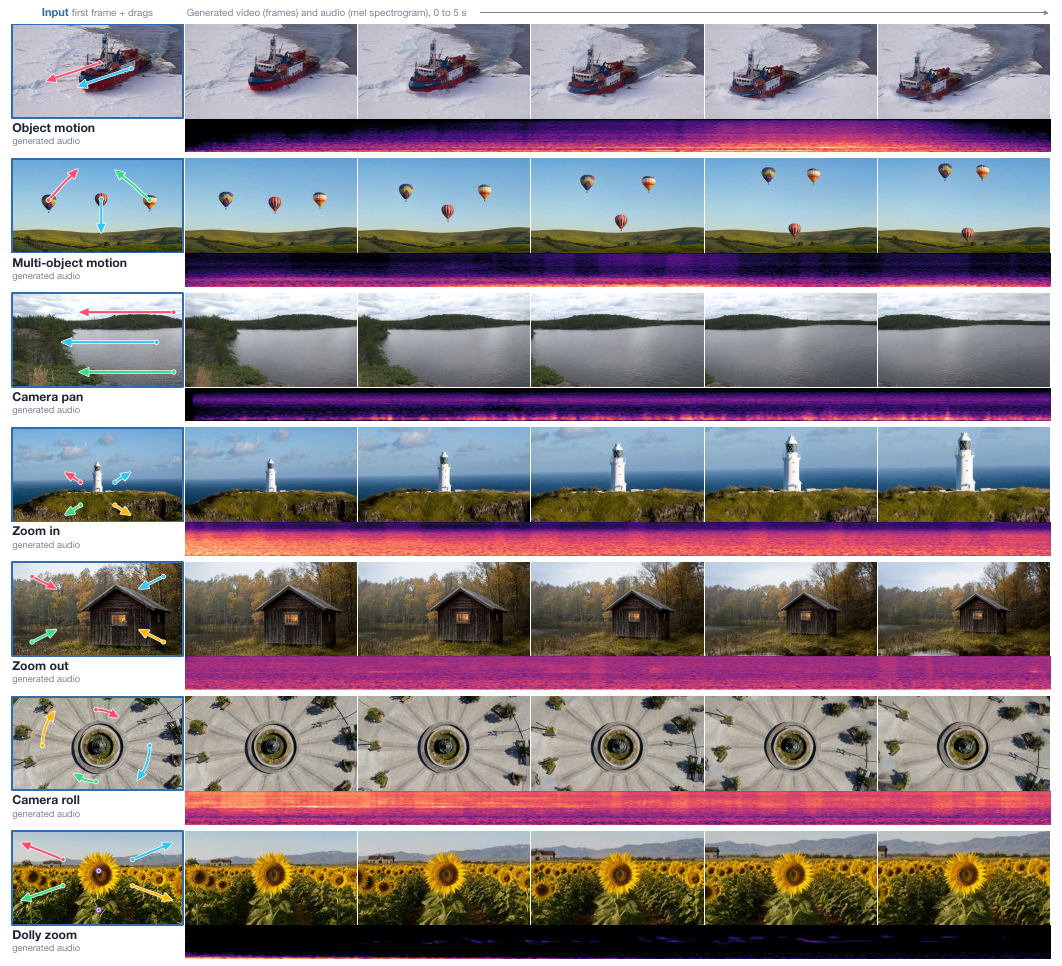}
  \caption{\textbf{Object motion and camera control with designed trajectories.}
  Each row shows the input first frame with a few of the input trajectories (arrows; rings mark points held in place), five generated frames, and the mel spectrogram of the generated audio over the 5\,s clip.}
  \label{fig:supp_motion}
\end{figure*}

\begin{figure*}[p]
  \centering
  \includegraphics[width=\linewidth]{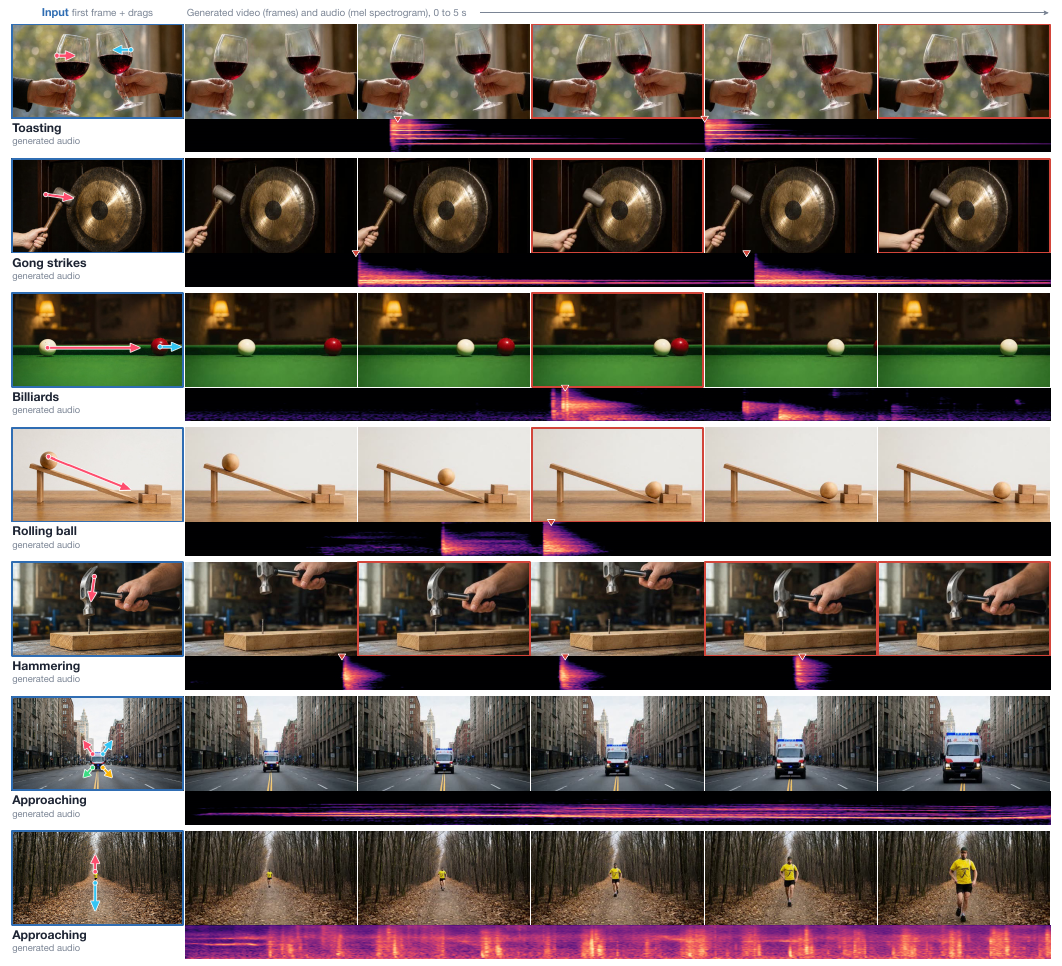}
  \caption{\textbf{Sounding actions and approaching objects with designed trajectories.}
  The layout follows \cref{fig:supp_motion}.
  Red triangles mark the contact times set by the trajectories, and the frames at a contact have a red border.}
  \label{fig:supp_sound}
\end{figure*}

\paragraph{Designed trajectories.}
\Cref{fig:supp_motion,fig:supp_sound} show results with trajectories that we design.
We specify the motion of each case as a transformation of a region or of the whole frame over time and derive dense trajectories from it: object motion translates the points on one or several objects; camera motion translates, scales, or rotates all points; the dolly zoom scales the background points and holds the points on the subject in place; an approaching object scales the points on the object.
For the sounding actions in \cref{fig:supp_sound}, the trajectories contain impacts at chosen frames.
In the five cases, an onset of the generated audio falls within two frames of each of these times.
For the two approaching objects, the audio level of the last second exceeds that of the first second by 10.3 and 5.1\,dB.

\begin{figure*}[p]
  \centering
  \includegraphics[width=\linewidth]{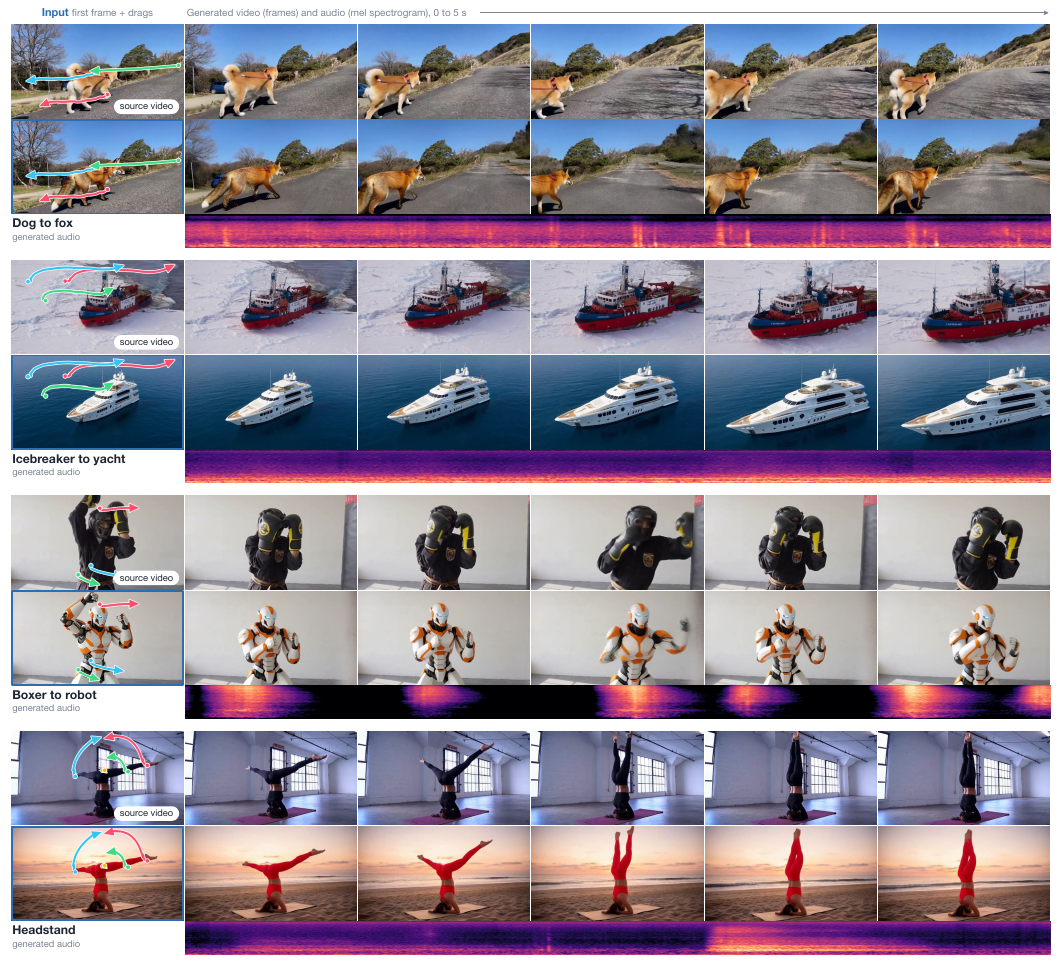}
  \caption{\textbf{Motion transfer.}
  For each case, the top row is the source video, and the bottom row is generated from an edited first frame and the trajectories of the source video.
  The same trajectories are drawn on both first frames.}
  \label{fig:supp_transfer}
\end{figure*}

\paragraph{Motion transfer.}
\Cref{fig:supp_transfer} shows motion transfer.
We take a clip of \dataset as the source, edit its first frame with Qwen-Image-Edit~\cite{qwenimage} to replace the subject or the scene, and generate from the edited frame, a caption of the edited content, and the trajectories of the source clip.
The generated videos reproduce the motion of the source, including camera motion (dog to fox, icebreaker to yacht) and articulated human motion (boxer to robot, headstand).

\begin{figure*}[p]
  \centering
  \includegraphics[width=\linewidth]{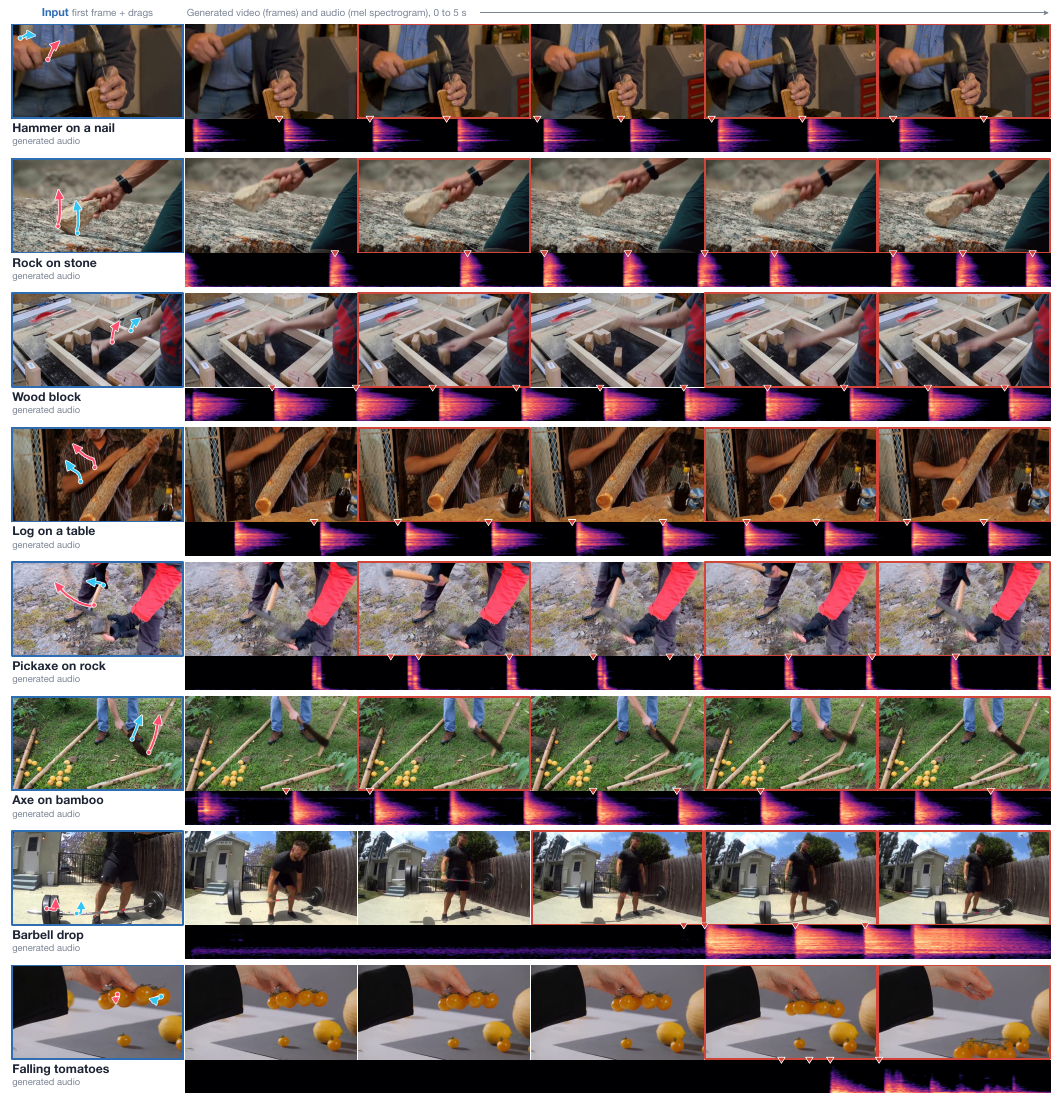}
  \caption{\textbf{Results of \method on \bench.}
  Each row shows the input first frame with two of the object trajectories, five generated frames, and the mel spectrogram of the generated audio.
  Red triangles mark the onsets of the reference motion (\cref{supp:bench:onsets}), and the frames at such an onset have a red border.}
  \label{fig:supp_bench_a}
\end{figure*}

\begin{figure*}[p]
  \centering
  \includegraphics[width=\linewidth]{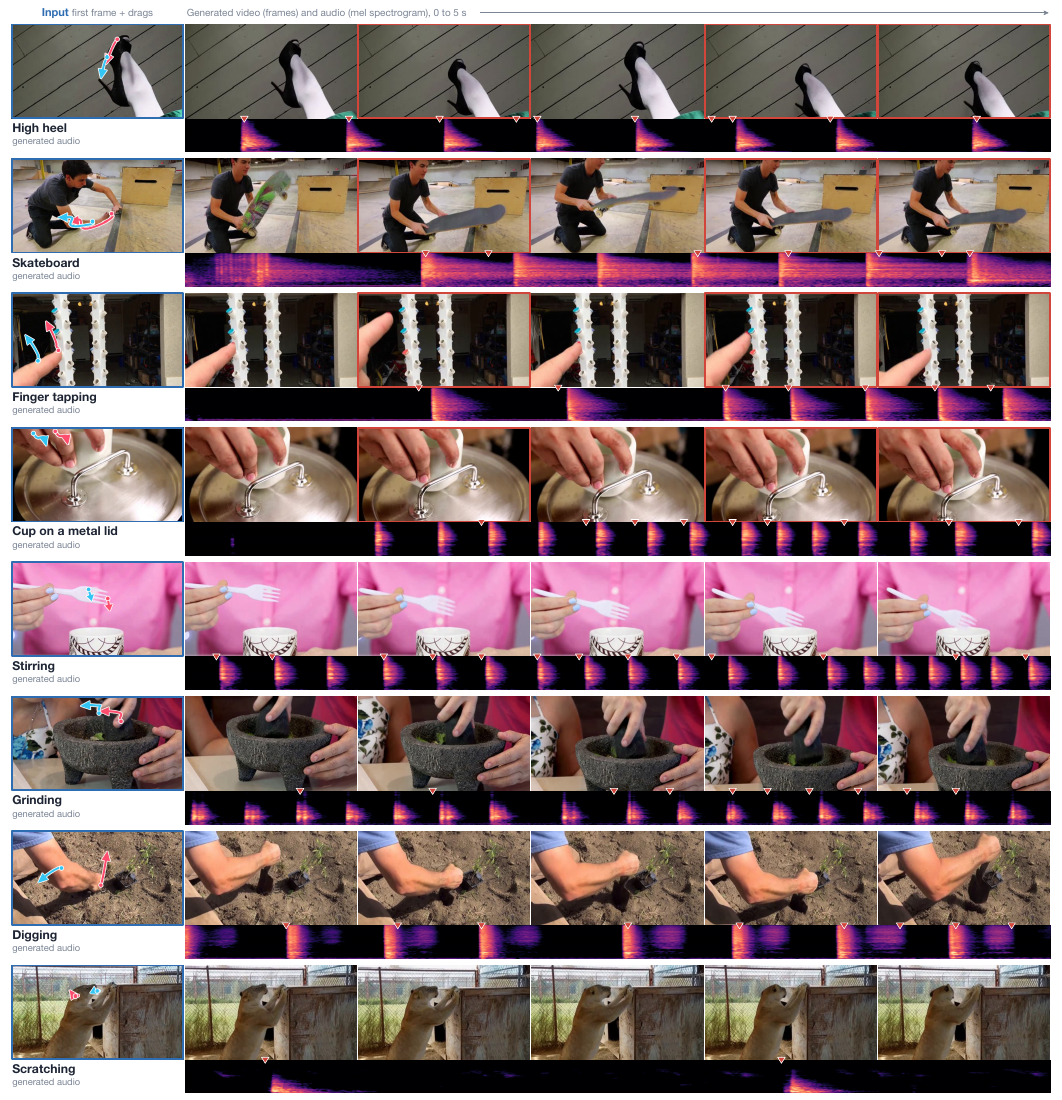}
  \caption{\textbf{Results of \method on \bench (continued).}
  The layout follows \cref{fig:supp_bench_a}.}
  \label{fig:supp_bench_b}
\end{figure*}

\paragraph{Results on \bench.}
\Cref{fig:supp_bench_a,fig:supp_bench_b} show results of \method on 16 clips of \bench with different subjects.
The generated videos follow the object trajectories, and most onsets of the reference motion are accompanied by an onset of the generated audio.

\begin{figure*}[p]
  \centering
  \includegraphics[width=\linewidth]{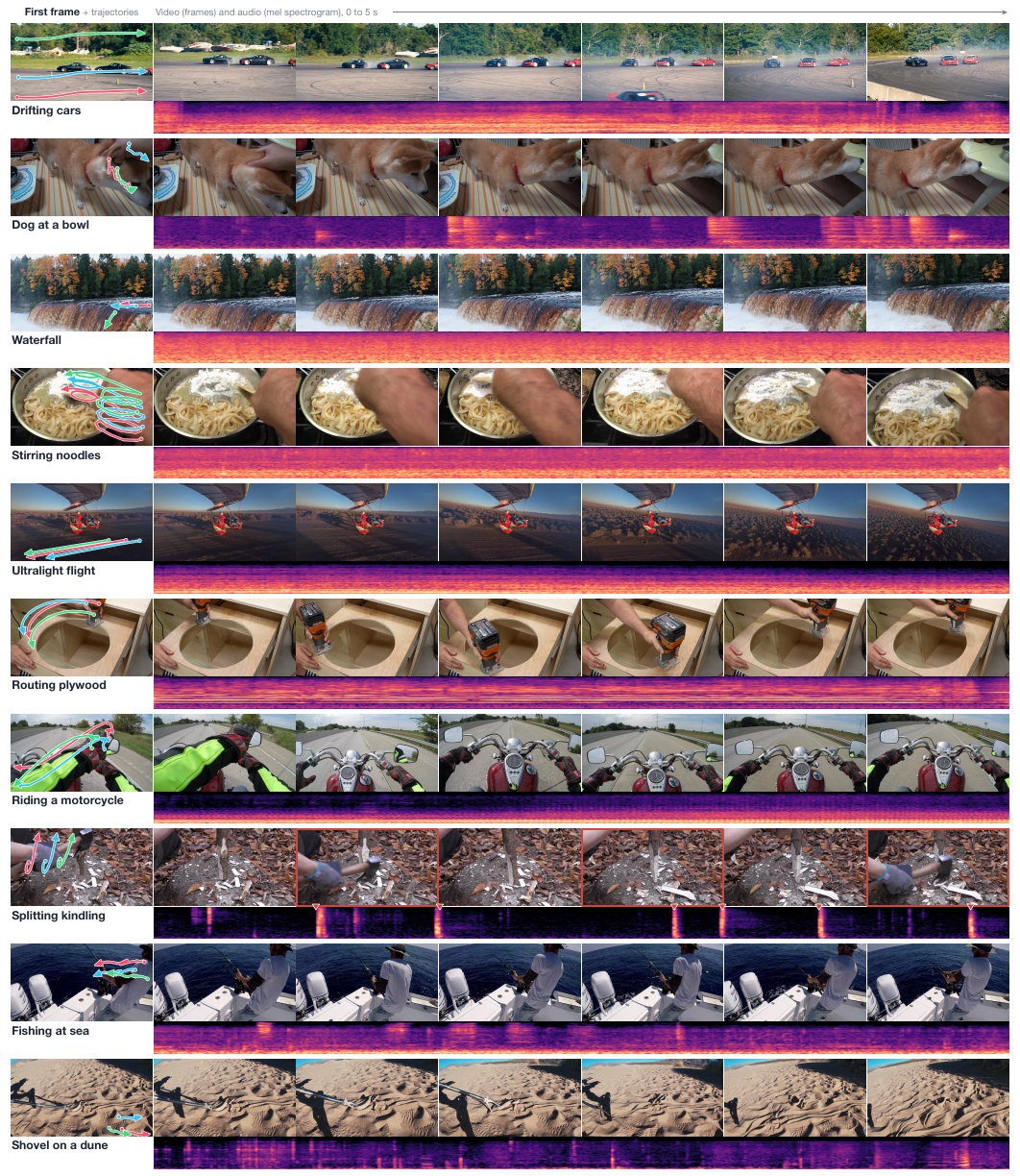}
  \caption{\textbf{Real clips of \dataset.}
  Each row shows the first frame with a few of the point trajectories of the clip (arrows), six later frames, and the mel spectrogram of the audio.
  Red triangles and red borders mark onsets of the audio.}
  \label{fig:supp_data_real}
\end{figure*}

\begin{figure*}[p]
  \centering
  \includegraphics[width=\linewidth]{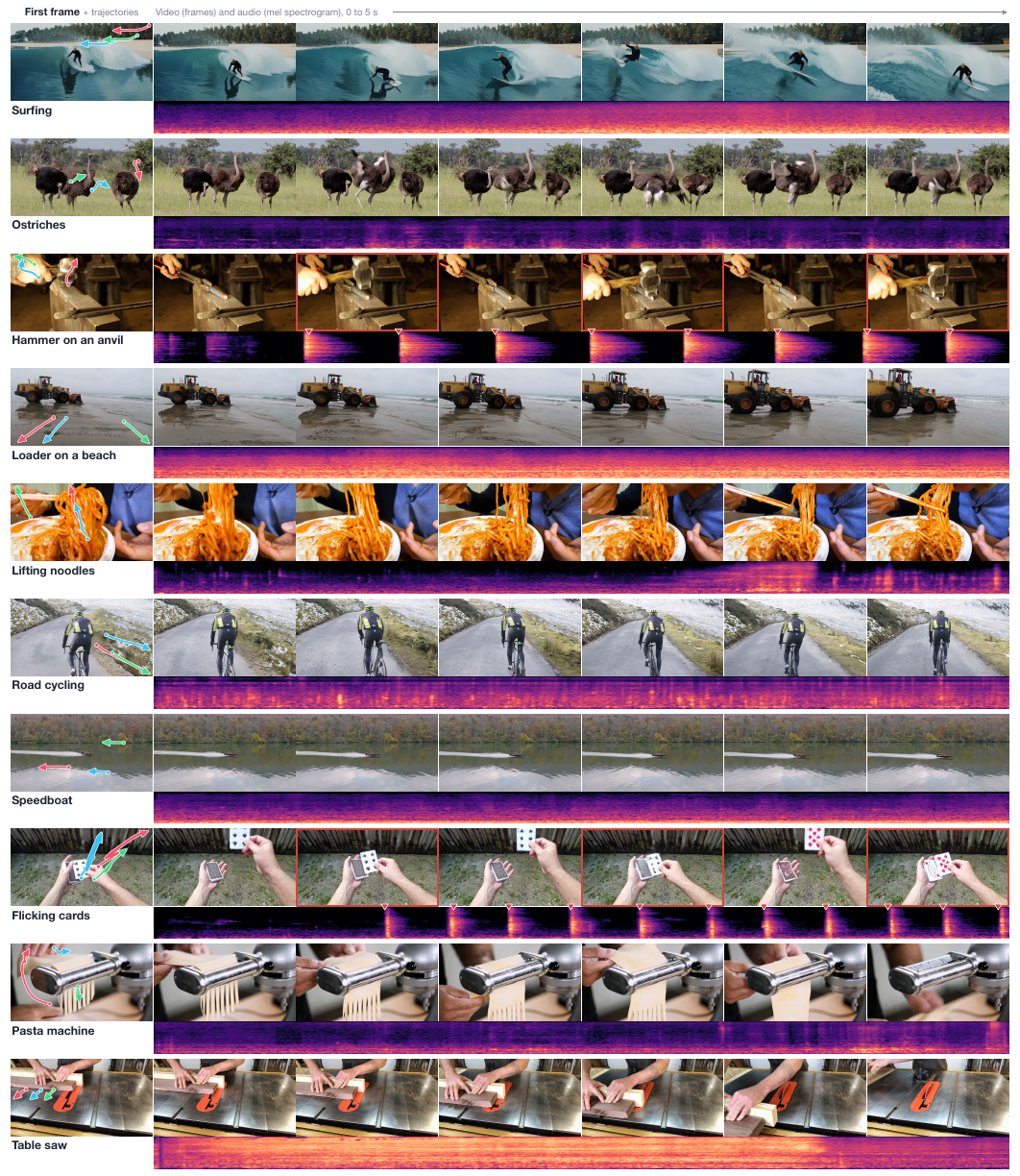}
  \caption{\textbf{Generated clips of \dataset.}
  The layout follows \cref{fig:supp_data_real}.}
  \label{fig:supp_data_gen}
\end{figure*}